\documentclass[11pt]{article}

\usepackage{acl}

\usepackage{times}
\usepackage{latexsym}

\usepackage[T1]{fontenc}

\usepackage[utf8]{inputenc}
\usepackage{newunicodechar}

\usepackage{microtype}

\usepackage{inconsolata}

\usepackage{graphicx}

\usepackage{multirow}
\usepackage{amsmath}
\usepackage{amssymb}
\usepackage{mathtools}
\usepackage{amsthm}
\usepackage{subcaption}
\usepackage{amssymb}
 \usepackage{pifont}
\usepackage{enumitem}
\usepackage{booktabs}
\usepackage{colortbl}
\usepackage{placeins}
\usepackage{stfloats}
\usepackage{floatrow}
\RawFloats[figure][float]
\usepackage{dsfont}
\usepackage{xurl} %
\newcommand{\ind}{\mathds{1}}
\newcommand{\lacepath}{AttnAlign\textsubscript{path}}
\newcommand{\laceqk}{AttnAlign\textsubscript{QK}}
\newcommand{\laceboth}{AttnAlign\textsubscript{path+QK}}

\title{Uncovering the Agentic Cost of Low-Rank Compression}

\author{
Daniel Agyei Asante\textsuperscript{1},
Yang Li\textsuperscript{1}\thanks{
 Corresponding author. 
 Email: \href{mailto:jerryyangli@gmail.com}{jerryyangli@gmail.com}.
 } \\
\textsuperscript{1}Iowa State University, United States \\
{\tt \{dasante, yangli1\}@iastate.edu}
}

\begin{document}
\maketitle

\begin{abstract}
Low-rank factorization reduces the per-call computation and
memory required by large language model (LLM) agents,
but its effects on agentic capabilities remain poorly understood.
We introduce LACE to systematically evaluate how low-rank factorization affects five agentic capabilities—workflow generation, tool use, complex instruction following, long-context understanding, and interactive real-world application.
Experiments with several low-rank factorization methods show that they degrade the evaluated agentic capabilities, with substantial score drops on our long-context understanding and interactive real-world application benchmarks. To investigate these performance drops, we compare the behavior of full and compressed models during multi-turn task execution and find that compressed agents fail to reuse relevant information already available in their interaction history and repeat unsuccessful actions despite error feedback from the environment. To complement this behavioral analysis, we further examine how low-rank factorization affects attention-weight distributions.
Our results show that compressed query/key projections shift attention-weight distributions away from those of the full model. We also find that moving a compressed agent’s attention weights halfway toward those of the full model during decoding increases its average task progress.
Guided by these findings, we investigate whether the performance losses of low-rank compressed agents can be mitigated using recovery strategies, including longer recovery, logit distillation, and AttnAlign, which aims to align the compressed model’s attention-weight distributions with those of the full model.
AttnAlign improves agent performance in most of the evaluated settings
without adding extra parameters or
inference-time operations.
\end{abstract}
\section{Introduction}

Large language models (LLMs) enable LLM agents to work toward user-specified goals through interactions with tools and environments. Agent systems such as MetaGPT~\cite{hong2024metagpt} and AutoGen~\cite{wu2024autogen} combine LLMs with planning modules, tool-use capabilities, and memory to support autonomous task execution. For example, a user may ask an LLM agent to find a dataset, analyze its content, and summarize the results. To complete this request, the agent must make several decisions, including how to plan its workflow, where to search, which tools to use, and when to adjust its approach based on observations from tool responses. Thus, the LLM agent operates in a recurring cycle of planning, action, and observation, with the LLM guiding its decisions at each step of the cycle \cite{yao2023react,wang2024autonomous}.

Completing a task through this cycle requires repeated calls to the LLM. For large models, each call requires substantial computation and can incur high inference latency~\citep{basel,flexgen}. In addition, large models require substantial memory to store their weights, and processing the agent's growing interaction history further increases memory use. These computational and memory requirements impose practical constraints on the deployment of LLM agents.

Model compression addresses these deployment bottlenecks by reducing model size, thereby reducing the memory and computational cost of each inference call. Common compression methods include quantization, which stores weights at lower numerical precision~\citep{frantar2023gptq}, and pruning, which removes weights judged less important to model performance~\citep{sun2024wanda}. Low-rank factorization offers another route by representing large weight matrices as products of smaller matrices~\citep{basel}. 
Recent methods show that low-rank factorization can reduce memory use, lower computational cost, and improve inference efficiency while maintaining competitive performance~\citep{fwswd,basel}.

These advantages make low-rank factorization attractive for LLM-based agents. However, existing low-rank factorization methods have primarily been evaluated in non-agentic settings, with evaluations commonly reporting language-modeling perplexity and task accuracy on language understanding, reasoning, and code generation benchmarks~\citep{basel,fwswd,noach}. It remains unclear whether low-rank factorization preserves the capabilities required for agents to achieve their goals.

There are several capabilities that LLM agents require to achieve their goals, including planning workflows with ordered subgoals, selecting and invoking tools correctly, satisfying multiple instruction constraints, understanding and using information from long contexts, and adapting their actions based on environmental feedback. ACBench~\citep{dong2025compressed} evaluates the impact of quantization and pruning on agentic capabilities.
However, how low-rank factorization affects these capabilities, which failure behaviors it introduces during task execution, and whether attention distortions contribute to those behaviors remain open questions.
Understanding the effects of low-rank factorization on agentic capabilities, the failure behaviors it introduces during task execution, and the role of attention distortions in those behaviors is essential to assessing its suitability for LLM agent deployment.

\begin{figure*}[ht]
\vspace{-4pt}
    \centering
\includegraphics[width=0.85\textwidth]{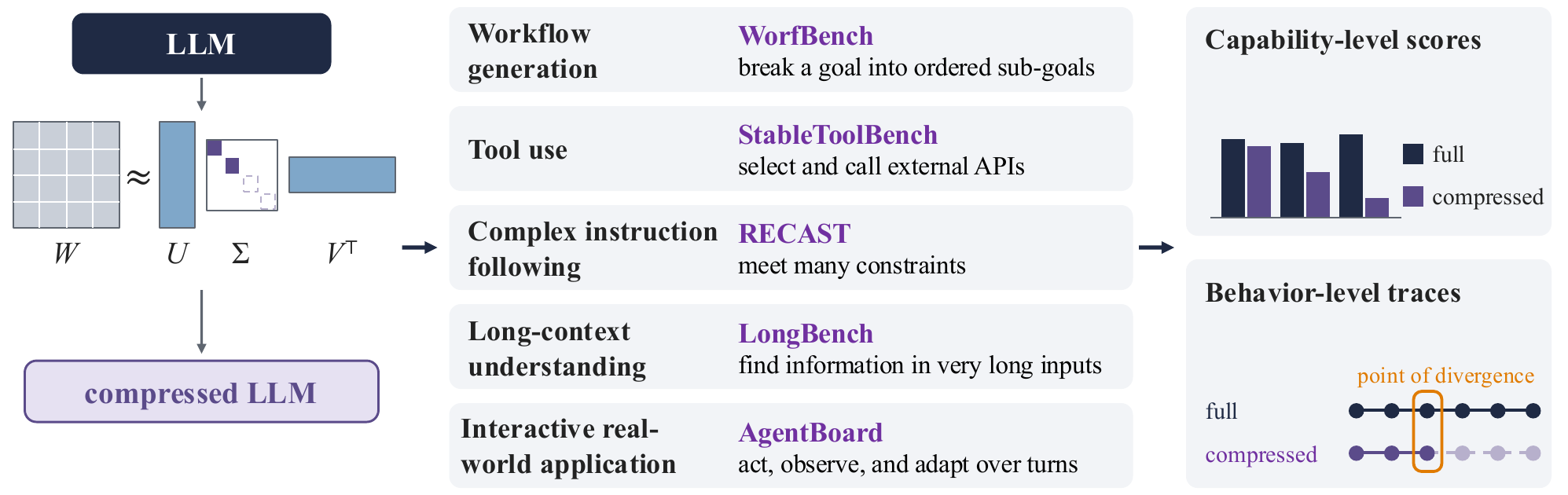}
  \caption{Overview of LACE. The agent’s underlying LLM is compressed using low-rank factorization. LACE evaluates the compressed LLM agent on several agentic capabilities. We compare full and compressed models using capability-level scores and aligned behavior traces to identify where their trajectories diverge.}

\label{fig:lacebench}
\end{figure*}

To address this gap, we introduce \textbf{LACE} (\textbf{L}ow-rank \textbf{A}gent \textbf{C}apability \textbf{E}valuation), which systematically evaluates how low-rank factorization affects the capabilities of LLM agents. 
LACE assesses five complementary capabilities 
(Figure~\ref{fig:lacebench}):
(i) \textit{workflow generation}, testing the agent's ability to decompose a main goal into ordered subgoals 
;
(ii) \textit{tool use}, testing the agent's ability to select appropriate tools and invoke them with valid arguments;
(iii) \textit{complex instruction following}, testing the agent's ability to satisfy multiple instruction constraints simultaneously;
(iv) \textit{long-context understanding}, testing the agent's ability to understand and use information from long contexts; and
(v) \textit{interactive real-world application}, testing the agent’s ability to combine several capabilities to complete real-world tasks. 

Our experiments reveal that low-rank factorization degrades the evaluated agentic capabilities. On our benchmarks, we observe substantial failures when compressed agents perform interactive real-world tasks (Section~\ref{sec:compression_effects}). To understand how these failures arise, we conduct a behavioral analysis focused on interactive real-world application. We find that low-rank compressed agents sometimes fail to select and reuse relevant information already available in their interaction history and repeat unsuccessful actions despite explicit error feedback (Tables~\ref{tab:todo-trace},~\ref{tab:alfworld-trace},~\ref{tab:weather-trace}). 

To complement these behavioral findings, we further analyze how low-rank factorization changes the attention assigned to different parts of the agent's interaction history. Our analysis shows that compressed models’ attention weights can differ from those of the full model.
We distinguish two sources of attention mismatch in low-rank agents: approximation errors in the query and key (Q/K) projections and accumulated hidden-state errors. First, even when given identical hidden states, low-rank Q/K projections produce attention-weight distributions that differ from those of the full-rank projections. Second, errors accumulated in preceding compressed layers cause the hidden states entering the compressed model’s Q/K projections to differ from those entering the full model’s Q/K projections. These hidden-state differences further increase the mismatch between the two models’ attention-weight distributions (Section~\ref{sec:lace-from-behavioral-to-shift}).

To recover the performance lost during agent compression, we explore several recovery strategies: longer recovery, logit distillation, and AttnAlign (Attention Alignment). AttnAlign aims to address the attention mismatch introduced by low-rank Q/K projections and the additional mismatch arising from accumulated hidden-state errors.

Our contributions are as follows:
\begin{itemize}
\item We introduce LACE to systematically and comprehensively evaluate how low-rank factorization affects five complementary agentic capabilities. 
 \item We analyze how low-rank factorization affects agent behavior during task execution and how it alters attention-weight distributions relative to the full model. We quantify failure behaviors using trajectory-level statistics and show how compressed Q/K projections and accumulated representation errors distort attention-weight distributions in compressed models. 
 Through attention replacement experiments with shuffled-attention controls, we show that moving the attention weights of compressed agents toward those of the full model improves task performance.

 \item We compare several strategies for recovering the performance of low-rank agents, including longer recovery, logit distillation, and AttnAlign, which aligns attention distributions to address the factorization-induced attention distortions identified in our analysis. By separately evaluating local Q/K alignment and path-level alignment, we identify path-level alignment as the main contributor to recovery gains, while local Q/K alignment provides limited additional benefit.

\end{itemize}

\section{Preliminaries}
\label{sec:preliminaries}

Low-rank compression approximates a weight matrix \(\mathbf{W}\in\mathbb{R}^{m\times n}\) as the product of two smaller matrices, \(\mathbf{W}\approx\widetilde{\mathbf{W}}=\mathbf{A}\mathbf{B}\), where \(\mathbf{A}\in\mathbb{R}^{m\times r}\), \(\mathbf{B}\in\mathbb{R}^{r\times n}\), and \(r<\min(m,n)\) is the retained rank. This factorization
replaces \(mn\) parameters with \(r(m+n)\), reducing storage
and computational cost when \(r(m+n)<mn\).
A standard technique for low-rank factorization is singular
value decomposition (SVD).  SVD factorizes \(\mathbf{W}\) as
\(\mathbf{W}=\mathbf{U}\boldsymbol{\Sigma}\mathbf{V}^{\top}\),
where \(\mathbf{U}\) and \(\mathbf{V}\) contain the orthonormal singular vectors of \(\mathbf{W}\), and \(\boldsymbol{\Sigma}\) is a diagonal matrix containing the non-negative singular values of \(\mathbf{W}\).
Retaining the leading \(r\) singular components gives
\(\mathbf{A}=\mathbf{U}_r\boldsymbol{\Sigma}_r\) and
\(\mathbf{B}=\mathbf{V}_r^{\top}\),
where \(\mathbf{U}_r\) and \(\mathbf{V}_r\) contain the singular vectors corresponding to the \(r\) largest singular values. 
\section{LACE}
In this section, we describe the agentic capabilities evaluated in LACE.
\subsection{Workflow Generation}

One of the capabilities required for LLM agents is to decompose complex goals into structured workflows of interdependent subgoals. We evaluate this capability using WorfBench~\cite{worfbench}, which covers real-world and simulated goals.

\textbf{Metrics.} For each goal, let $G_1, \dots, G_m$ be the gold subgoals in a correct execution order, and let $P_1, \dots, P_n$ be the subgoals predicted by the model, in the order the model writes them. We embed every subgoal with the sentence encoder \texttt{all-mpnet-base-v2} and compute the cosine similarity of every pair $(P_i, G_j)$. Predicted and gold subgoals are matched one-to-one, and a pair can be matched only if its similarity is above 0.6. Among all such matchings, we choose the one whose matched pairs have the largest sum of similarities. If $P_i$ is matched to $G_j$, we replace $P_i$ with the index $j$, and we remove the predicted subgoals that are not matched. The remaining indices, kept in the same order as the predicted subgoals, form the sequence $\mathbf{s}$. Let $c$ be the length of the longest increasing subsequence of $\mathbf{s}$. Following WorfBench, we compute precision as $c/n$ and recall as $c/m$, and report node-level F1, the harmonic mean of precision and recall, as the workflow score.

\subsection{Tool Use}

Tool use is the capability that lets an agent use external tools to help complete a given task. 
We evaluate tool-use capabilities using StableToolBench~\cite{guo2024stabletoolbench}, a stabilized evaluation environment built on ToolBench~\cite{qin2023toolllm}. 

\paragraph{Metrics.}

The model receives the user instruction and documentation for the available tools/APIs. 
At each step, the agent writes a thought, selects a tool, and supplies its arguments. The API server then returns the tool's response, which the agent uses in the next step. The trajectory ends when the agent calls the \texttt{Finish} tool to submit a final answer or report that it cannot solve the task. If the agent does not call \texttt{Finish}, the trajectory ends after 50 steps. Trajectories that reach this limit are counted as unsolved. Each trajectory is given, together with its original query, to a judge model (\texttt{gpt-4o}), which assigns a score of 1 for solved, 0.5 for unsure, and 0 for unsolved. We report the \emph{Solve rate}, computed as the mean score across all queries and averaged over three independent judging passes.

\subsection{Complex Instruction Following}

As an agent works to complete a task, it must satisfy multiple requirements, such as length limits, output formats, and content restrictions. A response that ignores or only partially satisfies these requirements can be unreliable. We evaluate agents’ ability to follow complex instructions using RECAST~\cite{recast}.
The constraints in RECAST fall into two categories: rule-based constraints, which can be checked precisely using scripts, and constraints involving tone or semantic content, which require subjective judgment.

\paragraph{Metrics.}
RECAST checks whether each constraint is satisfied using rule-based checks or LLM judgments. We report \texttt{total\_avg}, the proportion of constraints satisfied across all instructions.

\subsection{Long-Context Understanding}
Agents often receive long inputs, such as documents or tool responses, and must locate the relevant information or combine information scattered across different parts of the input to complete the given task. We evaluate agents' long-context understanding using three tasks from LongBench~\cite{bai2024longbench}, namely Qasper, 2WikiMultihopQA, and SAMSum.

\paragraph{Metrics.}
We report F1 for Qasper and 2WikiMultihopQA and ROUGE-L F1 scores for SAMSum.

\subsection{Interactive Real-World Application}
\label{sec:agentboard}

In deployment, agents must combine several capabilities to complete tasks. An agent may first plan a workflow by decomposing a goal into subgoals, then use tools to execute the subgoals while satisfying instruction constraints and tracking relevant information as its interaction history grows. Throughout execution, the agent must use new observations to guide subsequent actions and adjust its plan when needed. We evaluate these capabilities jointly in an end-to-end setting using AgentBoard~\citep{ma2024agentboard}, which provides multi-turn interactive real-world tasks.

\paragraph{Metrics.}
Following AgentBoard, we report \emph{progress rate} and \emph{success rate}. For each task, AgentBoard provides a sequence of annotated subgoals, with the final subgoal corresponding to the task's overall goal. These subgoals are not shown to the agent. After each step, AgentBoard checks which subgoals have been reached. Progress rate is the fraction of subgoals reached by the end of the trajectory, and success rate is the fraction of tasks whose overall goal is achieved, that is, whose progress rate reaches 100\%.

\section{Experimental Setup}

\paragraph{Models.}
We conduct our study using Qwen3-8B~\citep{yang2025qwen3} and Llama-3-8B-Instruct~\citep{grattafiori2024llama3}. These models differ substantially in their pretraining data, tokenizer design, and training methodology. Using different models helps establish that the observed trends are not specific to a single model family.

\paragraph{Low-Rank Compressed Models.}
We compress Qwen3-8B and Llama-3-8B-Instruct using SVD~\cite{noach}, FWSVD~\cite{fwswd}, and BASEL~\cite{basel}. We select these methods to cover different approaches to low-rank factorization: standard singular-value truncation, Fisher-weighted factorization, and semantic basis selection, respectively. We control the number of parameters retained using $k\%$, defined as the ratio of the sum of the retained singular values to the sum of all singular values. 
We label each compressed model using the compression method followed by the value of $k$.

\paragraph{Datasets.} Table~\ref{tab:lacebench_overview} (Appendix~\ref{app:datasets}) presents the datasets used to evaluate each capability in LACE.

\section{Effects of Low-Rank Compression on LLM Agents}
\label{sec:compression_effects}

We organize our evaluation around three research questions. \textbf{RQ1}: How does low-rank factorization affect
the performance of LLM agents compared with their
full-rank counterparts? 
\textbf{RQ2}: How does the number of parameters retained after compression affect agentic performance? \textbf{RQ3}: What failure behaviors emerge in low-rank compressed agents during task execution?

\begin{figure}[t]
\centering
\includegraphics[width=0.49\textwidth]{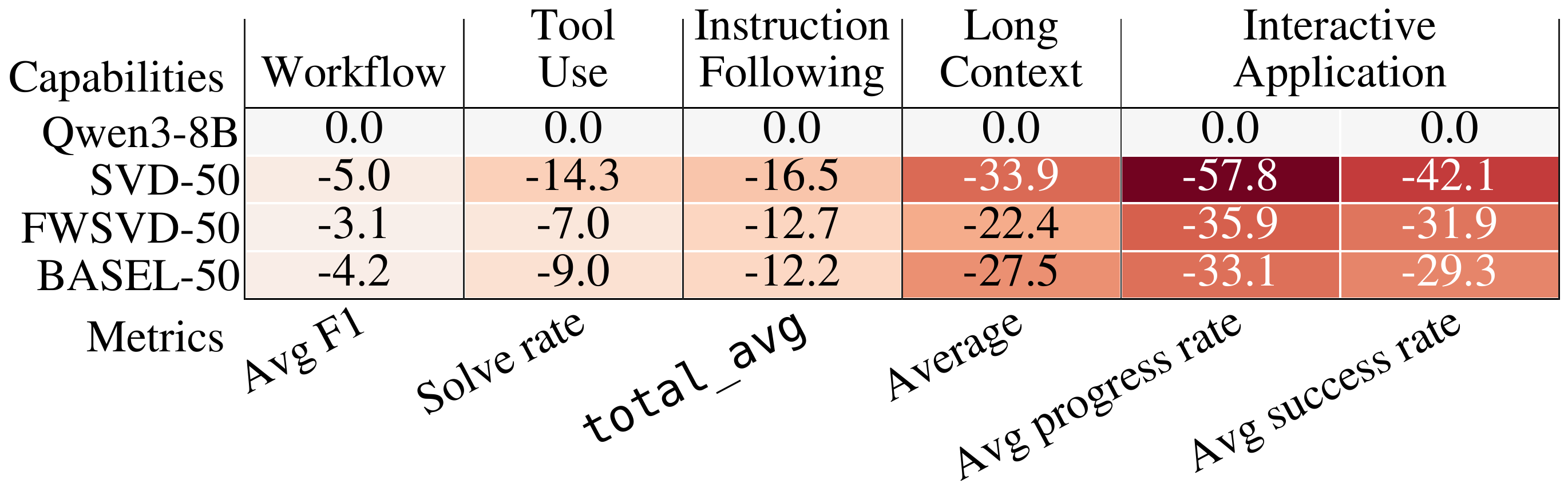}
\caption{
Results showing the impact of low-rank factorization on LLM agents.
Each cell reports the percentage-point change relative to the full Qwen3-8B  model.
For long-context understanding, we average the percentage-point changes across the three tasks.
Larger score drops do not necessarily mean that a capability is more sensitive to compression than the others, since metrics and experimental settings differ across benchmarks.
}
\label{fig:low-rank-agent-impact}
\end{figure}

\textbf{RQ1.} We compare the full Qwen3-8B model with its low-rank variants at $k=50$ across the five agentic capabilities. Workflow generation scores remain close to the full-model baseline, and scores on the other four capabilities fall below their respective baselines (Figure~\ref{fig:low-rank-agent-impact}). 

\textbf{RQ2.} We vary $k \in \{70, 50, 30\}$, with smaller $k$ corresponding to more aggressive compression. The performance in tool use, complex instruction following, long-context understanding, and interactive real-world application generally declines as $k$ decreases (Tables~\ref{tab:workflow} and~\ref{tab:tooluse}--\ref{tab:agentboard}). Workflow generation is relatively well preserved at $k=50$,
but exhibits larger performance losses at $k=30$, particularly
for SVD. 

Section~\ref{sec:behavioral-analysis} answers RQ3 by characterizing the failure behaviors of low-rank compressed agents.

\subsection{Behavioral Analysis }
\label{sec:behavioral-analysis}

We trace and compare the execution trajectories of the full and compressed models on the same AgentBoard instances to identify where their actions diverge and characterize the failure behaviors of compressed agents. The detailed paired traces are in Appendix~\ref{app:paired-traces}. In Tool-Operation and AlfWorld, the compressed model begins with the same action as the full model but subsequently fails to reuse observed information or revise ineffective actions after environmental feedback. In Tool-Query, the compressed model repeatedly retrieves information it already has and makes malformed tool calls, eventually reaching the step limit without returning an answer.

To broadly quantify these behavioral failures across all AgentBoard tasks, we define four metrics: repeated consecutive actions (repeat rate), trajectories ending with identical actions (loop ending rate), repeated actions after error feedback (ignored-error rate), and actions rejected as invalid by the environment (invalid-action rate). Appendix~\ref{app:failure-statistics} provides the full definitions of these measures. Compression raises all four rates substantially above those of the uncompressed model (Tables~\ref{tab:failure_stats} and~\ref{tab:failure_stats_llama}). For SVD-70, the repeat rate rises from \(6.7\%\) to \(77.5\%\), and the ignored-error rate rises from \(9.2\%\) to \(79.7\%\). These increases are consistent with the failure behaviors illustrated in the traces in Appendix~\ref{app:paired-traces}.

\subsection{Attention Drift
\label{sec:lace-from-behavioral-to-shift}}

The observed behavioral failures motivate us to examine how low-rank compression changes the distribution of attention over the agent's interaction history. 
To do this, we compare the attention-weight distributions of the full and compressed models using 100 multi-turn trajectories generated by the uncompressed Qwen3-8B model as inputs. 

For attention head \(h\) and query position \(t\), the scaled dot product of the query and key vectors produces an attention score \(\ell_{ts}^{h}\) for each context position \(s\), with corresponding attention weights \(\alpha_{ts}^{h}=\mathrm{softmax}_{s}(\ell_{ts}^{h})\). We use these attention scores and weights to assess how closely the compressed model preserves the full model’s attention through three complementary measures.
\textit{Logit similarity} measures the cosine similarity between \(\boldsymbol{\ell}^{h}\) and \(\widetilde{\boldsymbol{\ell}}^{h}\), where \(\boldsymbol{\ell}^{h}\) and \(\widetilde{\boldsymbol{\ell}}^{h}\) denotes the attention scores of the uncompressed / compressed model. For each head \(h\), these vectors contain the attention scores over all query positions \(t\) and context positions \(s\).
\textit{Top-1 agreement} measures whether the full and compressed models assign the highest attention score to the same context position for each query position. 
Finally, \textit{KL divergence} measures the difference between the full and compressed attention-weight distributions, computed as \(D_{\mathrm{KL}}(\boldsymbol{\alpha}_t^h\|\widetilde{\boldsymbol{\alpha}}_t^h)\), where \(\boldsymbol{\alpha}_t^h\) and  \(\widetilde{\boldsymbol{\alpha}}_t^h\) denotes the uncompressed / compressed model's attention weight distribution. We average logit similarity across heads, and Top-1 agreement and KL divergence across heads and query positions.

We consider two settings for the attention drift analysis: \textit{fixed-state Q/K} setting and  \textit{inference-path} setting.
In the \textit{fixed-state Q/K} setting, we run the compressed model and capture, at each selected layer, the hidden states that serve as inputs to its query and key weight matrices. Using these hidden states, we compute the attention-weight distributions respectively with the full-rank Q/K projections and their low-rank compressed counterparts.
Because the hidden states are identical in both computations, this setting better reflects the effect of compressing the query and key weight matrices.

In the \textit{inference-path} setting, we compare the attention distributions produced by the full and compressed models using hidden states from their respective forward paths. This setting goes beyond Q/K weight approximation error to capture the additional attention drift arising from representation errors accumulated in earlier compressed layers.

Under the fixed-state Q/K setting, SVD-70 and SVD-50 retain high mean logit similarity (\(0.974\) and \(0.947\)), yet Top-1 agreement is only \(0.613\) and \(0.481\), respectively. Thus, similar attention-score patterns can yield different highest-scoring context positions. The mean KL divergence is \(0.315\) for SVD-70 and \(0.451\) for SVD-50.
The attention distributions diverge further under the
inference-path setting
(Figure~\ref{fig:lace-attention-probe-not-fixed}).
For SVD-70 and SVD-50, logit similarity falls to \(0.796\) and \(0.709\), Top-1 agreement to \(0.286\) and \(0.158\), and KL divergence rises to \(1.858\) and \(3.081\), respectively.

These findings show that low-rank factorization shifts attention-weight distributions, including which context positions receive the most attention. The shift is larger under the inference-path setting, where each model uses its own hidden states, than under the fixed-state Q/K setting. To test whether these attention shifts contribute to the observed behavioral failures, we perform an attention replacement experiment in which we move the attention weights of the compressed model (SVD-70 and FWSVD-70) toward those of the uncompressed model at steps where the compressed agent takes an action that fails. With this replacement, the compressed model generally assigns a higher probability than before to the action taken by the uncompressed model. 
We also apply the attention replacement throughout the compressed agent's task execution and observe that the average progress rate of the compressed agent (SVD-70) increases from 17.2\% to 35.8\% (Appendix~\ref{app:attention-failure}). These observations provide a concrete motivation for investigating whether preserving attention distributions can improve agent performance. In Section~\ref{sec:lace-recovery-method}, we introduce training objectives designed to reduce these attention distortions, and in Section~\ref{sec:recovery-results}, we assess the effectiveness of these objectives in improving agent performance.

\begin{figure*}[!ht]
\vspace{-4pt}
    \centering
\includegraphics[width=0.85\textwidth]{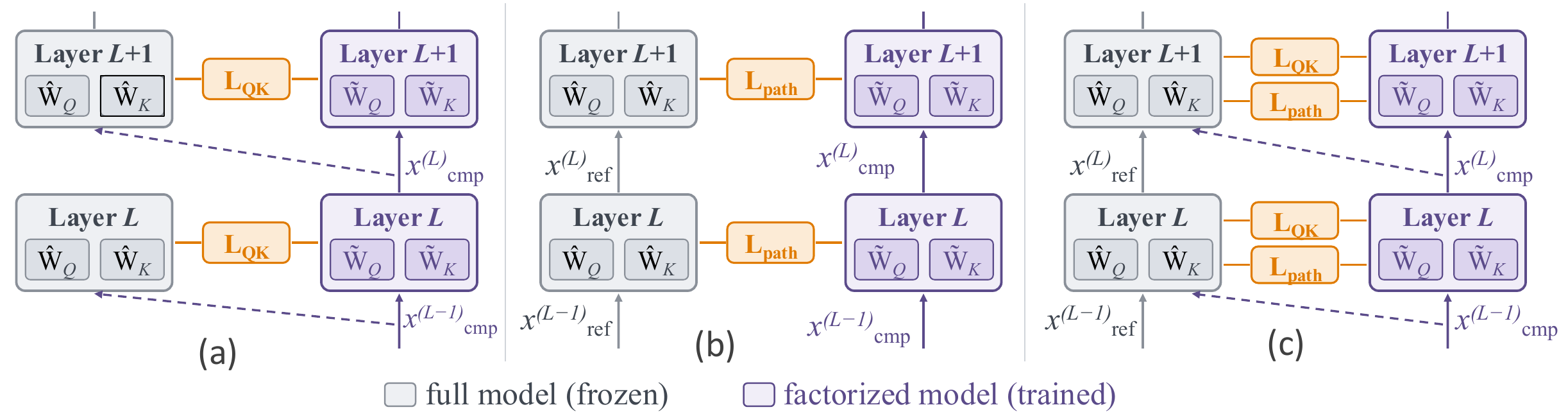}
  \caption{\textbf{(a)} \(\mathcal{L}_{\mathrm{QK}}\) uses the same compressed hidden state
\(\mathbf{x}_{\mathrm{cmp}}\). 
\textbf{(b)} \(\mathcal{L}_{\mathrm{path}}\) uses the hidden states of each model.
\textbf{(c)} \laceboth{} combines the two alignment objectives.}
  \label{fig:lace_method_diagram}
\end{figure*}

\section{Recovering Agent Performance}
\label{sec:recovery}

Having observed the performance degradation caused by low-rank factorization, we investigate strategies for recovering the lost agent performance.
We describe the recovery strategies in Section~\ref{sec:lace-recovery-method}.

\subsection{Recovery Strategies}
\label{sec:lace-recovery-method}

\paragraph{Longer recovery and logit distillation.}
To recover performance lost during low-rank factorization, existing methods often fine-tune the compressed model using the task loss~\citep{basel,fwswd}. In the \emph{longer recovery strategy}, we extend this fine-tuning stage by training with the task loss alone for more epochs than standard recovery to test whether additional optimization improves agent performance. The
\emph{Logit distillation strategy} adds the KL divergence between the next-token distributions of the full model and the compressed model to the task loss. This strategy tests whether matching the full model's output distributions, rather than its attention-weight distributions, improves agent performance.

\paragraph{Attention Alignment.}
Let \(\widehat{\mathbf{W}}_Q^{(l)}\) and \(\widehat{\mathbf{W}}_K^{(l)}\)
denote the full model's query and key projection
matrices at layer \(l\), and let
\(\widetilde{\mathbf{W}}_Q^{(l)}\) and
\(\widetilde{\mathbf{W}}_K^{(l)}\) denote their low-rank counterparts.
Let \(\mathbf{x}_{\mathrm{ref}}^{(l)}\) and \(\mathbf{x}_{\mathrm{cmp}}^{(l)}\) denote the hidden states of the full and compressed models at layer \(l\), respectively. For compactness, we write \(A^{(l)}(\mathbf{x};\mathbf{W}_Q,\mathbf{W}_K)\) for the attention-weight distributions computed from \(\mathbf{x}\) using the specified Q/K projections.
We define two attention-alignment objectives to address the two sources of attention mismatch identified in Section~\ref{sec:lace-from-behavioral-to-shift}.

\textit{Local Q/K alignment:}
We align the attention-weight distributions produced by
the full and compressed Q/K projections using the
compressed model's hidden states (Figure~\ref{fig:lace_method_diagram}a). This objective targets the attention distortion introduced by the low-rank factorization of the Q/K weight matrices, as observed in the fixed-state Q/K setting.
We compute
\(\boldsymbol{\alpha}_{*}^{(l)} = A^{(l)}\!\left( \mathrm{sg}(\mathbf{x}_{\mathrm{cmp}}^{(l)}); \widehat{\mathbf{W}}_Q^{(l)},\widehat{\mathbf{W}}_K^{(l)} \right)\) and \(\widetilde{\boldsymbol{\alpha}}_{*}^{(l)} = A^{(l)}\!\left( \mathrm{sg}(\mathbf{x}_{\mathrm{cmp}}^{(l)}); \widetilde{\mathbf{W}}_Q^{(l)},\widetilde{\mathbf{W}}_K^{(l)} \right)\).
Here, \(\mathrm{sg}(\cdot)\) denotes stop-gradient, which prevents updates to preceding compressed layers.
We define the local Q/K loss as
\(\mathcal{L}_{\mathrm{QK}} = D_{\mathrm{KL}}\!\left( \boldsymbol{\alpha}_{*}^{(l)} \| \widetilde{\boldsymbol{\alpha}}_{*}^{(l)} \right)\).

\textit{Path-level alignment:} 
Our inference-path analysis shows larger attention mismatches when the full and compressed models use hidden states produced by their respective preceding layers.
Following attention distillation~\citep{wang2020minilm,jiao2020tinybert}, we align attention-weight distributions along the full and compressed models’ respective forward paths to reduce this mismatch.
We compute
\(\boldsymbol{\alpha}_{\mathrm{ref}}^{(l)} = A^{(l)}\!\left( \mathbf{x}_{\mathrm{ref}}^{(l)}; \widehat{\mathbf{W}}_Q^{(l)},\widehat{\mathbf{W}}_K^{(l)} \right)\) and \(\widetilde{\boldsymbol{\alpha}}^{(l)} = A^{(l)}\!\left( \mathbf{x}_{\mathrm{cmp}}^{(l)}; \widetilde{\mathbf{W}}_Q^{(l)},\widetilde{\mathbf{W}}_K^{(l)} \right)\),
and define the path-level loss as
\(\mathcal{L}_{\mathrm{path}} = D_{\mathrm{KL}}\!\left( \boldsymbol{\alpha}_{\mathrm{ref}}^{(l)} \| \widetilde{\boldsymbol{\alpha}}^{(l)} \right)\). We optimize both the current Q/K weights and the parameters of preceding compressed layers using gradients from \(\mathcal{L}_{\mathrm{path}}\) to reduce attention mismatch. 

Let $\mathcal{L}_{\mathrm{task}}$ denote the task loss used for post-compression recovery, which targets overall model performance but does not explicitly constrain attention-weight distributions. We augment $\mathcal{L}_{\mathrm{task}}$ with the local Q/K and path-level alignment objectives to guide post-compression recovery, and we call this approach AttnAlign. We define the recovery objective for AttnAlign as
\(
\mathcal{L} = \mathcal{L}_{\mathrm{task}} + \lambda_{\mathrm{path}}\mathcal{L}_{\mathrm{path}} + \lambda_{\mathrm{QK}}\mathcal{L}_{\mathrm{QK}},
\)
where $\lambda_{\mathrm{path}}$ and $\lambda_{\mathrm{QK}}$ control the contributions of the path-level and local Q/K alignment losses, respectively. We consider three variants: \lacepath{} ($\lambda_{\mathrm{QK}}=0$), \laceqk{ ($\lambda_{\mathrm{path}}=0$), and \laceboth{} which combines both losses. We use AttnAlign to test whether reducing the attention distortions identified in our analysis improves agent performance.

\subsection{Effectiveness of the Recovery Strategies}
\label{sec:recovery-results}
We evaluate the recovery strategies on interactive real-world application. We focus on this capability for two reasons. First, it requires coordinating multiple capabilities, including planning, tool use, instruction following, and long-context understanding, while adapting to environmental feedback. This reflects how agents operate in real-world settings. Second, our results show substantial losses in task completion under compression in this setting (Section~\ref{sec:compression_effects}). 

Across the six compressed Qwen3-8B models (Table~\ref{tab:lace-final-ci}), the longer recovery strategy increases the average progress rate for three models (by up to \(2.32\) points) and decreases it for the remaining three. The logit distillation strategy increases the average progress rate only for SVD-50 (by \(1.35\) points) and decreases it for the other five models.

\lacepath{} improves both average progress and success rate over standard task-loss recovery for all eight evaluated compressed models, with 95\% confidence intervals that exclude zero for seven of the eight progress gains and five of the eight success gains. \laceboth{} improves both metrics for six of them (Tables~\ref{tab:lace-final-ci}, \ref{tab:lace-final-ci-llama}, \ref{tab:lace-ablation-ci}, and~\ref{tab:lace-ablation-ci-llama}). Path-level alignment contributes most of these gains, whereas local Q/K alignment (\laceqk{}) increases average progress rate only slightly and sometimes lowers it. Combining both objectives (\laceboth{}) improves over \lacepath{} in both average progress and success rate only for Qwen3-8B SVD-70 and Llama-3-8B-Instruct SVD-50. The progress gains from AttnAlign$_{\mathrm{path}}$ are largest for SVD-70 in both model families, while the gains for Qwen3-8B FWSVD and BASEL range from 0.26 to 6.84 percentage points. When recovery of Qwen3-8B SVD-70, FWSVD-70, and BASEL-70 is run with three different random seeds, \lacepath{} improves both averages for every seed (Appendix~\ref{app:seeds}). Appendix~\ref{app:path-sg} reports the results of \lacepath{} when the gradient of \(\mathcal{L}_{\mathrm{path}}\) is stopped from flowing into the preceding compressed layers.

These results suggest that attention alignment generally outperforms the longer recovery and logit distillation strategies, although the magnitude of improvement varies across compression methods and levels.

\paragraph{Attention preservation.} We also evaluate how the AttnAlign variants improve alignment between the
attention-weight distributions of full and compressed
models under the \textit{inference-path setting}, where
each model uses hidden states produced by its own forward path. We use the same trajectories as in Section~\ref{sec:lace-from-behavioral-to-shift}. For SVD-50, \lacepath{}, \laceqk{}, and \laceboth{} increase mean Top-1 agreement from \(0.158\) to \(0.491\), \(0.178\), and \(0.527\), while reducing mean KL divergence from \(3.081\) to \(1.438\), \(2.737\), and \(1.351\), respectively (Figure~\ref{fig:lace-svd-inference}). For FWSVD-50, the same variants increase mean Top-1 agreement from \(0.683\) to \(0.750\), \(0.684\), and \(0.749\), while reducing mean KL divergence from \(0.829\) to \(0.561\), \(0.821\), and \(0.564\), respectively (Figure~\ref{fig:lace-fwsvd-inference}). These findings show that the variants with path-level alignment better preserve the reference model's attention behavior, whereas local Q/K alignment alone changes it little.

\begin{figure*}[ht]
\centering
\begin{subfigure}[ht]{0.49\textwidth}
    \centering
    \includegraphics[width=\linewidth]{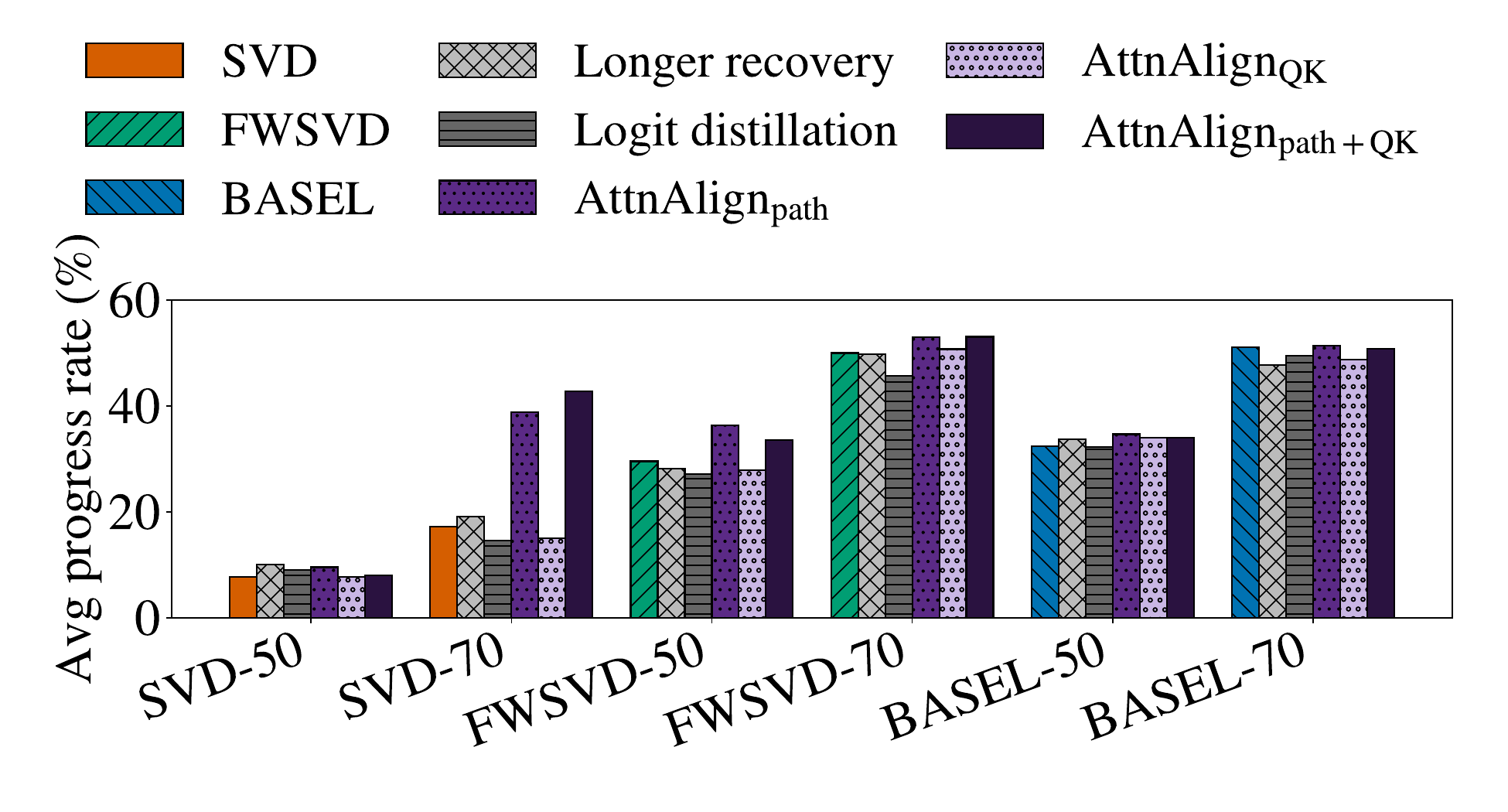}
    \caption{Progress rate}
    \label{fig:lace-agentboard-progress}
\end{subfigure}
\hfill
\begin{subfigure}[ht]{0.47\textwidth}
    \centering
    \includegraphics[width=\linewidth]{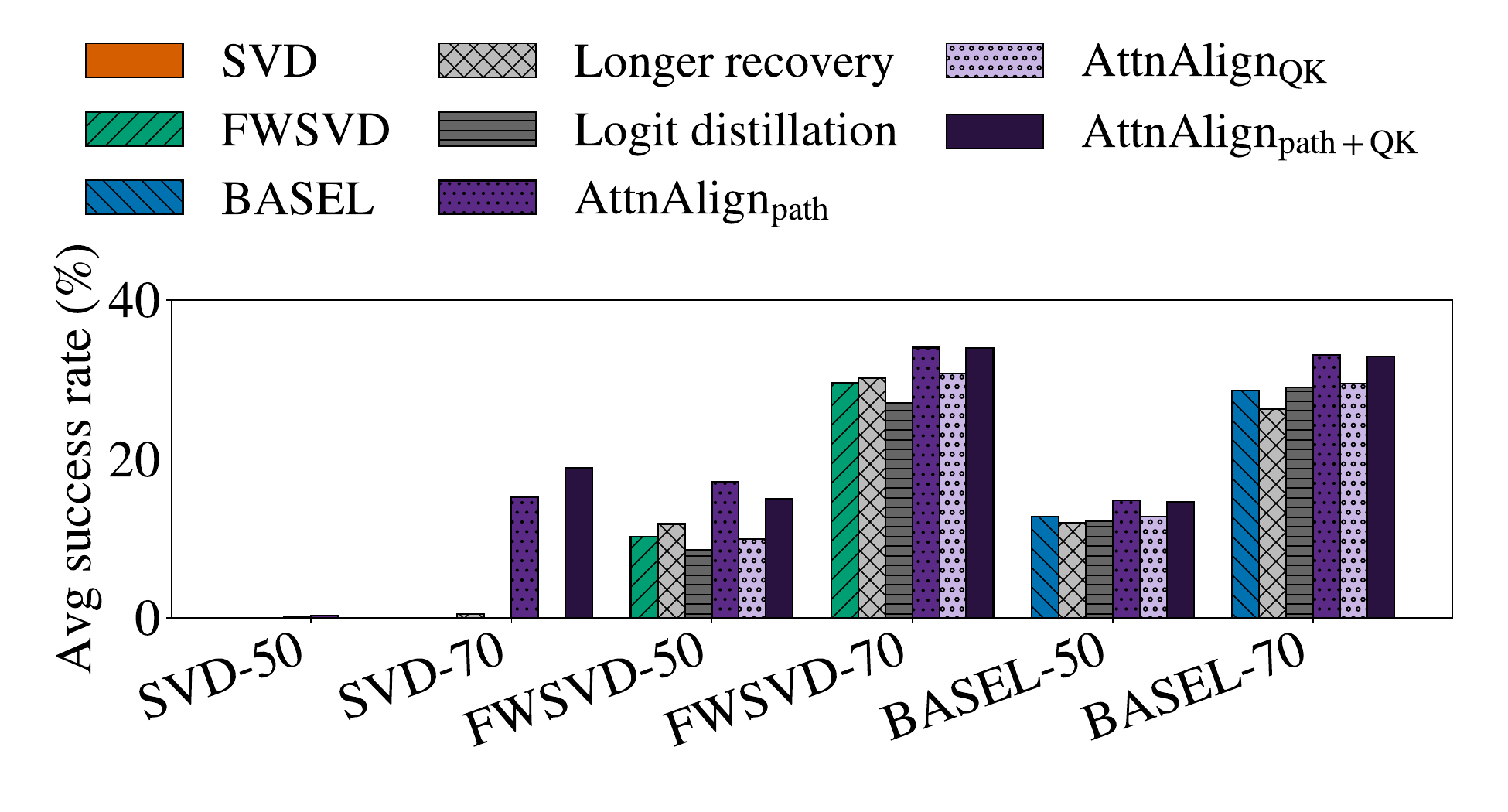}
    \caption{Success rate}
    \label{fig:lace-agentboard-success}
\end{subfigure}

\caption{
Average progress and success rates of the recovery strategies for compressed Qwen3-8B. SVD, FWSVD, and BASEL denote the task-loss recovery baselines. Exact values are reported in Tables~\ref{tab:lace-final-qwen} and~\ref{tab:lace-agentboard}.}
\label{fig:lace-agentboard-results}
\end{figure*}

\section{Related Work}
\label{sec:related-work}

LLM-based agent systems such as
MetaGPT~\cite{hong2024metagpt} and
AutoGen~\cite{wu2024autogen} use LLMs as their reasoning
engine to perform tasks through interactions with tools
and environments. These systems add planning modules, tool-use capabilities,
and memory to the LLM to support autonomous task execution. During multi-turn task execution, the agent repeatedly calls
the LLM for decisions, increasing computational
cost and inference latency. Model compression offers a way to address these demands by
reducing model size, thereby lowering memory requirements,
per-call computation, and inference latency. ACBench~\cite{dong2025compressed} evaluates how compressing
models using quantization and pruning affects their agentic
capabilities.

Low-rank factorization, a widely used model compression method, approximates weight matrices
with products of smaller factors. Early work uses SVD to
retain leading singular components
\citep{noach}. Building on SVD, FWSVD estimates parameter importance using Fisher information and uses these estimates to weight reconstruction errors during compression~\citep{fwswd}. BASEL, a semantic approach to model compression, uses the magnitude of relearned singular values to prune bases less important for the target application~\citep{basel}.
Existing low-rank methods are primarily evaluated
on language modeling and static downstream tasks, leaving
their effects on agentic capabilities unknown.
We investigate how low-rank factorization affects agentic capabilities and analyze the behavioral failures of compressed agents during task execution. We also study strategies for recovering agent performance lost during compression, including longer recovery, logit distillation, and attention alignment (AttnAlign), which aims to reduce the attention distortions identified in our analysis. We discuss further related work in Appendix~\ref{app:additional-related-work}.

\section{Conclusion}
\label{sec:conclusion}

We provide a comprehensive evaluation of the impact of low-rank factorization on the capabilities of LLM agents. Our findings show that low-rank factorization degrades the evaluated agentic capabilities, with substantial score drops on our long-context understanding and interactive real-world application benchmarks. We investigate how these score drops manifest during task execution and find that compressed agents can fail to reuse relevant information from their history. These failures prompted us to examine how low-rank factorization affects the model's attention to information in the agent's interaction history. Our analysis shows that compressing the query and key weight matrices alters attention distributions, and representation errors accumulated in preceding compressed layers further shift these distributions from those of the full model. To recover the agent performance lost during compression, we explored a bag of tricks for post-compression recovery, including longer recovery, logit distillation, and AttnAlign, a recovery framework that aligns attention distributions to address the observed attention distortions.
 AttnAlign, in particular its path-level variant, improves agent performance in most of the evaluated settings.

\bibliography{references}

\appendix
\section{Datasets and Benchmarks}
\label{app:datasets}

Table~\ref{tab:lacebench_overview} maps the five capabilities evaluated in LACE to their evaluation benchmarks and datasets used for compression. 

\begin{table*}[!b]
\centering
\small
\caption{Agentic capabilities evaluated in LACE, with their corresponding compression datasets and evaluation benchmarks.}
\label{tab:lacebench_overview}
\begin{tabular}{@{}lll@{}}
\toprule
\textbf{Agentic capability} & \textbf{Compression data} & \textbf{Evaluation benchmark} \\
\midrule
Workflow generation
 & WorfBench train \citep{worfbench}
 & WorfBench \citep{worfbench} \\
Tool use
 & ToolBench G1--G3 DFS \citep{qin2023toolllm}
 & StableToolBench \citep{guo2024stabletoolbench} \\
Complex instruction following
 & RECAST-30K \citep{recast}
 & RECAST \citep{recast} \\
\multirow{3}{*}{Long-context understanding}
 & Qasper train \citep{dasigi2021qasper}
 & LongBench--Qasper \citep{bai2024longbench} \\
 & 2WikiMultihopQA train \citep{ho2020constructing}
 & LongBench--2WikiMQA \citep{bai2024longbench} \\
 & SAMSum train \citep{gliwa2019samsum}
 & LongBench--SAMSum \citep{bai2024longbench} \\
Interactive real-world application
 & AgentGym AgentTraj-L \citep{xi2024agentgym}
 & AgentBoard \citep{ma2024agentboard} \\
\bottomrule
\end{tabular}
\end{table*}

\section{Compression Pipeline}
\label{app:compression-pipeline}

We use \(k\%\) to control the size of the compressed models. SVD, FWSVD, and BASEL employ different procedures for selecting and retaining components, resulting in different parameter counts. Consequently, the same value of \(k\) does not necessarily yield the same number of parameters across methods. We report the actual parameter counts in each capability's results to make these differences explicit. The recovery strategies in Section~\ref{sec:recovery} add no parameters, so their models have the same parameter counts as the corresponding compressed models.

Our goal is to investigate how low-rank factorization affects agentic capabilities across different methods and compression levels. Although exact parameter matching across methods is not feasible due to differences in their compression procedures, we compare models of comparable sizes and evaluate multiple values of \(k\) to provide a more comprehensive understanding of agent behavior under compression. 

\section{Detailed Results for LACE}
\label{app:lacebench-results}

This appendix presents the detailed results supporting the capability-level analysis in Section~\ref{sec:compression_effects}. We report results for workflow generation (Appendix~\ref{app:workflow-results}), tool use (Appendix~\ref{app:tool-use-results}), complex instruction following (Appendix~\ref{app:instruction-results}), long-context understanding (Appendix~\ref{app:long-context-results}), and interactive real-world application (Appendix~\ref{app:interactive-results}).

\subsection{Workflow Generation}
\label{app:workflow-results}

Tables~\ref{tab:workflow} and~\ref{tab:workflow-llama} report WorfBench node-level F1 across the seven domains for Qwen3-8B and Llama-3-8B-Instruct, respectively. 

\begin{table*}[!ht]
\centering
\small
\setlength{\tabcolsep}{6pt}
\caption{Workflow generation: F1 (\%) for Qwen3-8B and its low-rank compressed variants. Params (B) is the number of model parameters in billions.}
\resizebox{\textwidth}{!}{%
\begin{tabular}{lrccccccc|c}
\toprule
\textbf{Model} & \textbf{Params (B)} & \textbf{Wikihow} $\uparrow$ & \textbf{ToolBench} $\uparrow$ & \textbf{ToolAlpaca} $\uparrow$ & \textbf{Lumos} $\uparrow$ & \textbf{AlfWorld} $\uparrow$ & \textbf{WebShop} $\uparrow$ & \textbf{OS} $\uparrow$ & \textbf{Avg} $\uparrow$ \\
\midrule
Qwen3-8B & 8.19 & 82.69 & 74.16 & 78.05 & 79.94 & 76.46 & 70.67 & 80.78 & 77.53 \\
\midrule
SVD-70      & 6.28 & 78.49 & 74.64 & 78.69 & 77.98 & 76.27 & 71.16 & 77.84 & 76.44 \\
SVD-50      & 4.42 & 69.29 & 69.69 & 71.20 & 72.49 & 75.57 & 70.61 & 78.67 & 72.50 \\
SVD-30      & 2.93 & 0.86 & 0.45 & 0.00 & 11.58 & 19.19 & 24.66 & 54.14 & 15.84 \\
\midrule
FWSVD-70    & 5.89 & 80.91 & 74.75 & 77.67 & 79.42 & 75.97 & 70.14 & 82.34 & 77.32 \\
FWSVD-50    & 4.01 & 73.60 & 74.46 & 73.18 & 73.40 & 75.57 & 70.81 & 80.15 & 74.45 \\
FWSVD-30    & 2.57 & 61.17 & 59.16 & 57.64 & 61.77 & 73.88 & 65.73 & 73.04 & 64.63 \\
\midrule
BASEL-70    & 6.46 & 80.20 & 75.25 & 74.64 & 78.66 & 74.61 & 71.61 & 80.40 & 76.48 \\
BASEL-50    & 4.59 & 72.97 & 72.07 & 75.07 & 74.72 & 75.40 & 69.83 & 73.18 & 73.32 \\
BASEL-30    & 3.08 & 62.21 & 62.10 & 63.32 & 66.99 & 74.98 & 65.25 & 74.67 & 67.07 \\
\bottomrule
\end{tabular}}
\label{tab:workflow}
\end{table*}

\begin{table*}[!ht]
\centering
\small
\setlength{\tabcolsep}{6pt}
\caption{Workflow generation: F1 (\%) for Llama-3-8B-Instruct and its low-rank compressed variants.}
\resizebox{\textwidth}{!}{%
\begin{tabular}{lrccccccc|c}
\toprule
\textbf{Model} & \textbf{Params (B)} & \textbf{Wikihow} $\uparrow$ & \textbf{ToolBench} $\uparrow$ & \textbf{ToolAlpaca} $\uparrow$ & \textbf{Lumos} $\uparrow$ & \textbf{AlfWorld} $\uparrow$ & \textbf{WebShop} $\uparrow$ & \textbf{OS} $\uparrow$ & \textbf{Avg} $\uparrow$ \\
\midrule
Llama-3-8B-Instruct & 8.03 & 81.97 & 73.25 & 74.57 & 77.50 & 73.35 & 71.58 & 80.87 & 76.16 \\
\midrule
SVD-70 & 6.04 & 79.14 & 76.51 & 73.21 & 75.87 & 76.38 & 73.28 & 80.72 & 76.44 \\
SVD-50 & 4.22 & 68.34 & 69.80 & 66.79 & 69.14 & 77.09 & 72.24 & 72.30 & 70.81 \\
SVD-30 & 2.74 & 5.17 & 5.25 & 4.56 & 17.91 & 60.34 & 28.66 & 47.89 & 24.25 \\
\midrule
FWSVD-70 & 5.82 & 80.42 & 75.71 & 76.86 & 76.21 & 76.06 & 75.08 & 76.02 & 76.62 \\
FWSVD-50 & 3.99 & 74.59 & 72.67 & 69.91 & 74.23 & 75.86 & 72.82 & 76.06 & 73.73 \\
FWSVD-30 & 2.54 & 66.00 & 62.65 & 60.76 & 64.98 & 77.01 & 63.81 & 67.03 & 66.04 \\
\midrule
BASEL-70 & 6.21 & 80.21 & 74.38 & 74.43 & 76.63 & 75.33 & 73.72 & 78.00 & 76.10 \\
BASEL-50 & 4.38 & 72.24 & 74.45 & 69.65 & 73.11 & 76.59 & 75.44 & 80.56 & 74.58 \\
BASEL-30 & 2.89 & 64.42 & 62.05 & 64.14 & 66.13 & 76.64 & 67.88 & 75.66 & 68.13 \\
\bottomrule
\end{tabular}}
\label{tab:workflow-llama}
\end{table*}

\subsection{Tool Use}
\label{app:tool-use-results}

ToolBench~\cite{qin2023toolllm} uses APIs from RapidAPI, which organizes external services into \emph{categories}, \emph{tools}, and \emph{collections}. A category represents a broad domain, such as weather or finance, while a tool corresponds to a specific RapidAPI product within a category. A collection is a human-curated bundle of tools that are useful together and may span multiple categories.

The StableToolBench~\cite{guo2024stabletoolbench} test sets use two separate axes. The first axis, G1/G2/G3, describes how many tools the task needs and where those tools come from. G1 tasks can be solved with APIs from a single tool. G2 tasks require APIs from multiple tools in the same category. G3 tasks require APIs from multiple tools sampled from the same collection.

The second axis describes what is new at test time relative to training. In the \emph{Instruction} split, the tools are similar to the ones used in training, but the user query is new. In the \emph{Tool} split, the query uses a tool that was not seen during training, but it comes from a category that was seen. In the \emph{Category} split, the query uses a tool from a category that was not seen during training. Combining these axes gives the six evaluation subsets we report: G1-Instruction, G1-Tool, G1-Category, G2-Instruction, G2-Category, and G3-Instruction.

Table~\ref{tab:tooluse} reports StableToolBench solve rates for Qwen3-8B across the six evaluation subsets. 

\begin{table*}[ht]
\centering
\small
\caption{Tool use: solve rate (\%) for Qwen3-8B and its low-rank compressed variants.}
\resizebox{\textwidth}{!}{%
\begin{tabular}{lrccccccc}
\toprule
\textbf{Model} & \textbf{Params (B)} & \textbf{G1-Inst} $\uparrow$ & \textbf{G1-Tool} $\uparrow$ & \textbf{G1-Cat} $\uparrow$ & \textbf{G2-Inst} $\uparrow$ & \textbf{G2-Cat} $\uparrow$ & \textbf{G3-Inst} $\uparrow$ & \textbf{Avg} $\uparrow$ \\
\midrule
Qwen3-8B & 8.19 & $57.2 \pm 0.9$ & $55.4 \pm 1.5$ & $59.8 \pm 0.5$ & $54.5 \pm 1.5$ & $56.7 \pm 0.0$ & $52.7 \pm 0.8$ & 56.07 \\
SVD-70 & 6.28 & $52.5 \pm 0.6$ & $47.9 \pm 0.9$ & $55.9 \pm 1.0$ & $46.0 \pm 2.3$ & $49.4 \pm 0.9$ & $48.6 \pm 0.8$ & 50.05 \\
SVD-50 & 4.42 & $48.8 \pm 1.2$ & $37.9 \pm 0.5$ & $42.6 \pm 0.8$ & $41.5 \pm 1.0$ & $39.7 \pm 3.2$ & $39.9 \pm 0.8$ & 41.73 \\
SVD-30 & 2.93 & $6.8 \pm 0.8$ & $7.1 \pm 0.4$ & $8.7 \pm 1.2$ & $5.8 \pm 0.7$ & $2.6 \pm 0.9$ & $7.4 \pm 1.2$ & 6.41 \\
\midrule
FWSVD-70 & 5.97 & $57.6 \pm 0.5$ & $54.4 \pm 0.2$ & $55.4 \pm 0.9$ & $47.4 \pm 1.0$ & $58.3 \pm 1.6$ & $53.6 \pm 2.8$ & 54.45 \\
FWSVD-50 & 4.09 & $51.7 \pm 0.2$ & $47.7 \pm 0.5$ & $47.2 \pm 0.4$ & $50.0 \pm 1.3$ & $46.8 \pm 3.0$ & $50.8 \pm 0.0$ & 49.05 \\
FWSVD-30 & 2.64 & $36.9 \pm 0.6$ & $21.8 \pm 0.9$ & $17.3 \pm 0.4$ & $25.1 \pm 1.3$ & $29.2 \pm 1.6$ & $33.3 \pm 2.0$ & 27.28 \\
\midrule
BASEL-70 & 6.46 & $56.1 \pm 0.8$ & $52.8 \pm 1.1$ & $56.8 \pm 0.9$ & $42.9 \pm 0.6$ & $48.7 \pm 0.9$ & $50.8 \pm 0.0$ & 51.36 \\
BASEL-50 & 4.59 & $56.8 \pm 0.2$ & $42.3 \pm 1.3$ & $49.5 \pm 1.3$ & $48.1 \pm 1.6$ & $39.4 \pm 1.6$ & $46.4 \pm 0.8$ & 47.11 \\
BASEL-30 & 3.09 & $40.8 \pm 0.7$ & $31.9 \pm 0.5$ & $28.0 \pm 1.2$ & $38.6 \pm 1.9$ & $18.3 \pm 0.0$ & $33.6 \pm 0.7$ & 31.87 \\
\bottomrule
\end{tabular}}
\label{tab:tooluse}
\end{table*}

\subsection{Complex Instruction Following}
\label{app:instruction-results}

Table~\ref{tab:recast} reports instruction following results for Qwen3-8B and Llama-3-8B-Instruct.

\begin{table*}[!ht]
\centering
\small
\caption{Complex instruction following: \texttt{total\_avg} (\%) scores for uncompressed and low-rank compressed Qwen3-8B and Llama-3-8B-Instruct.}
\begin{tabular}{lrcrc}
\toprule
 & \multicolumn{2}{c}{\textbf{Qwen3-8B}} & \multicolumn{2}{c}{\textbf{Llama-3-8B-Instruct}} \\
\cmidrule(lr){2-3}\cmidrule(lr){4-5}
\textbf{Model} & \textbf{Params (B)} & \textbf{total\_avg} $\uparrow$ & \textbf{Params (B)} & \textbf{total\_avg} $\uparrow$ \\
\midrule
Uncompressed & 8.19 & 74.15 & 8.03 & 74.50 \\
\midrule
SVD-70 & 6.28 & 69.29 & 6.04 & 67.27 \\
SVD-50 & 4.42 & 57.65 & 4.22 & 48.76 \\
SVD-30 & 2.93 & 7.32 & 2.74 & 9.26 \\
\midrule
FWSVD-70 & 5.90 & 70.24 & 5.82 & 67.97 \\
FWSVD-50 & 4.01 & 61.41 & 3.99 & 53.82 \\
FWSVD-30 & 2.56 & 34.47 & 2.54 & 31.31 \\
\midrule
BASEL-70 & 6.46 & 69.96 & 6.21 & 69.93 \\
BASEL-50 & 4.59 & 61.99 & 4.38 & 60.39 \\
BASEL-30 & 3.08 & 43.54 & 2.89 & 44.25 \\
\bottomrule
\end{tabular}
\label{tab:recast}
\end{table*}

\subsection{Long-Context Understanding}
\label{app:long-context-results}

\begin{table}[ht]
\centering
\small
\caption{Long-context understanding: ROUGE-L F1 (\%) on SAMSum for Qwen3-8B and its low-rank compressed variants.}
\begin{tabular}{lrc}
\toprule
\textbf{Model} & \textbf{Params (B)} & \textbf{ROUGE-L F1} $\uparrow$ \\
\midrule
Qwen3-8B    & 8.19 & 49.14 \\
\midrule
SVD-70      & 6.28 & 41.41 \\
SVD-50      & 4.42 & 24.43 \\
SVD-30      & 2.93 & 9.0  \\
\midrule
FWSVD-70    & 5.80 & 45.78 \\
FWSVD-50    & 3.91 & 22.68 \\
FWSVD-30    & 2.50 & 15.03 \\
\midrule
BASEL-70    & 6.46 & 45.41 \\
BASEL-50    & 4.59 & 23.77 \\
BASEL-30    & 3.08 & 11.93 \\
\bottomrule
\end{tabular}
\label{tab:longctx-samsum}
\end{table}

\begin{table}[ht]
\centering
\small
\caption{Long-context understanding: F1 (\%) on Qasper for Qwen3-8B and its low-rank compressed variants.}
\begin{tabular}{lrc}
\toprule
\textbf{Model} & \textbf{Params (B)} & \textbf{F1} $\uparrow$ \\
\midrule
Qwen3-8B    & 8.19 & 49.73 \\
\midrule
SVD-70      & 6.28 & 34.97 \\
SVD-50      & 4.42 & 5.33 \\
SVD-30      & 2.93 & 0.13 \\
\midrule
FWSVD-70    & 5.80 & 45.93 \\
FWSVD-50    & 3.92 & 18.88 \\
FWSVD-30    & 2.51 & 0.12 \\
\midrule
BASEL-70    & 6.45 & 37.20 \\
BASEL-50    & 4.59 & 14.51 \\
BASEL-30    & 3.08 & 0.24 \\
\bottomrule
\end{tabular}
\label{tab:longctx-qasper}
\end{table}

\begin{table}[ht]
\centering
\small
\caption{Long-context understanding: F1 (\%) on 2WikiMultihopQA for Qwen3-8B and its low-rank compressed variants.}
\begin{tabular}{lrc}
\toprule
\textbf{Model} & \textbf{Params (B)} & \textbf{F1} $\uparrow$ \\
\midrule
Qwen3-8B    & 8.19 & 89.71 \\
\midrule
SVD-70      & 6.28 & 79.09 \\
SVD-50      & 4.42 & 57.09 \\
SVD-30      & 2.93 & 27.90 \\
\midrule
FWSVD-70    & 5.46 & 82.31 \\
FWSVD-50    & 3.64 & 79.79 \\
FWSVD-30    & 2.34 & 30.32 \\
\midrule
BASEL-70    & 6.46 & 81.21 \\
BASEL-50    & 4.59 & 67.69 \\
BASEL-30    & 3.08 & 41.89 \\
\bottomrule
\end{tabular}
\label{tab:longctx-2wiki}
\end{table}

Tables~\ref{tab:longctx-samsum}, \ref{tab:longctx-qasper}, and~\ref{tab:longctx-2wiki} report Qwen3-8B results on SAMSum, Qasper, and 2WikiMultihopQA, respectively. We use ROUGE-L F1 to evaluate dialogue summarization on SAMSum and F1 to evaluate question answering on Qasper and 2WikiMultihopQA.

\subsection{Interactive Real-World Application}
\label{app:interactive-results}

We use seven AgentBoard tasks:
(1) \textit{AlfWorld}, where the agent navigates and manipulates objects in a
household environment;
(2) \textit{Jericho}, where it plays text-adventure games through short
commands;
(3) \textit{PDDL}, where it solves classical planning problems one operator at
a time;
(4) \textit{WebShop}, where it searches and clicks through an online
store;
(5) \textit{Tool-Query}, where it answers questions by calling read-only APIs
for domains such as weather, movies, and academic papers;
(6) \textit{Tool-Operation}, where it manages a to-do list in a real Todoist account (projects containing tasks with due dates, priorities, durations and locations) through API tools; and
(7) \textit{ScienceWorld}, where it completes simple science experiments in a
simulated lab.

Tables~\ref{tab:agentboard} and~\ref{tab:agentboard-llama} report AgentBoard progress and success rates for Qwen3-8B and Llama-3-8B-Instruct across all seven tasks. Appendix~\ref{sec:case-study-todo} examines the execution failures through paired traces and failure statistics.

\begin{table*}[ht]
\caption{Interactive real-world application: progress rate / success rate (\%) for Qwen3-8B
and its low-rank compressed variants.}
\label{tab:agentboard}
\centering
\resizebox{\textwidth}{!}{%
\begin{tabular}{lclcccccccc}
\toprule
\textbf{Model} & \textbf{Params (B)} & \textbf{Metrics} & \textbf{AlfWorld} & \textbf{Jericho} & \textbf{PDDL} & \textbf{Tool-Query} & \textbf{Tool-Operation} & \textbf{ScienceWorld} & \textbf{WebShop} & \textbf{Avg} \\
\midrule
\multirow{2}{*}{Qwen3-8B} & \multirow{2}{*}{8.19} & Progress rate $\uparrow$ & 97.0 & 20.2 & 37.1 & 66.2 & 79.8 & 80.7 & 77.4 & 65.5 \\
         & & Success rate $\uparrow$  & 93.3 & 0.0  & 16.7 & 36.7 & 55.0 & 52.2 & 41.0 & 42.1 \\
\midrule
\multirow{2}{*}{SVD-70}   & \multirow{2}{*}{6.28} & Progress rate $\uparrow$ & 10.9 & 0.0  & 0.0  & 26.0 & 30.6 & 25.4 & 27.2 & 17.2 \\
         & & Success rate $\uparrow$  & 0.0  & 0.0  & 0.0  & 0.0  & 0.0  & 0.0  & 0.0  & 0.0 \\
\addlinespace[2pt]
\multirow{2}{*}{SVD-50}   & \multirow{2}{*}{4.42} & Progress rate $\uparrow$ & 9.2  & 0.0  & 0.0  & 8.3  & 27.0 & 1.6  & 7.6  & 7.7 \\
         & & Success rate $\uparrow$  & 0.0  & 0.0  & 0.0  & 0.0  & 0.0  & 0.0  & 0.0  & 0.0 \\
\addlinespace[2pt]
\multirow{2}{*}{SVD-30}   & \multirow{2}{*}{2.93} & Progress rate $\uparrow$ & 15.7 & 0.0  & 0.0  & 1.7  & 5.1  & 24.3 & 0.7  & 6.8 \\
         & & Success rate $\uparrow$  & 0.0  & 0.0  & 0.0  & 0.0  & 0.0  & 0.0  & 0.0  & 0.0 \\
\midrule
\multirow{2}{*}{FWSVD-70} & \multirow{2}{*}{5.82} & Progress rate $\uparrow$ & 81.0 & 5.0  & 7.0  & 53.4 & 65.4 & 63.2 & 75.2 & 50.0 \\
         & & Success rate $\uparrow$  & 76.1 & 0.0  & 1.7  & 23.3 & 25.0 & 43.3 & 37.5 & 29.6 \\
\addlinespace[2pt]
\multirow{2}{*}{FWSVD-50} & \multirow{2}{*}{3.94} & Progress rate $\uparrow$ & 79.8 & 0.0  & 0.0  & 28.9 & 36.8 & 6.2  & 55.1 & 29.6 \\
         & & Success rate $\uparrow$  & 63.4 & 0.0  & 0.0  & 0.0  & 0.0  & 1.1  & 7.2  & 10.2 \\
\addlinespace[2pt]
\multirow{2}{*}{FWSVD-30} & \multirow{2}{*}{2.53} & Progress rate $\uparrow$ & 13.5 & 0.0  & 0.0  & 10.4 & 24.3 & 10.3 & 10.0 & 9.8 \\
         & & Success rate $\uparrow$  & 0.8  & 0.0  & 0.0  & 0.0  & 0.0  & 0.0  & 0.0  & 0.1 \\
\midrule
\multirow{2}{*}{BASEL-70} & \multirow{2}{*}{6.46} & Progress rate $\uparrow$ & 88.1 & 0.0  & 6.3  & 53.2 & 68.9 & 67.4 & 74.2 & 51.1 \\
         & & Success rate $\uparrow$  & 82.1 & 0.0  & 1.7  & 20.0 & 20.0 & 44.4 & 31.9 & 28.6 \\
\addlinespace[2pt]
\multirow{2}{*}{BASEL-50} & \multirow{2}{*}{4.59} & Progress rate $\uparrow$ & 65.3 & 0.0  & 0.0  & 33.7 & 38.6 & 34.7 & 54.7 & 32.4 \\
         & & Success rate $\uparrow$  & 54.5 & 0.0  & 0.0  & 8.3  & 5.0  & 11.1 & 10.4 & 12.8 \\
\addlinespace[2pt]
\multirow{2}{*}{BASEL-30} & \multirow{2}{*}{3.08} & Progress rate $\uparrow$ & 33.0 & 0.0  & 0.0  & 12.4 & 24.3 & 44.3 & 11.7 & 18.0 \\
         & & Success rate $\uparrow$  & 15.7 & 0.0  & 0.0  & 0.0  & 0.0  & 10.0 & 0.0  & 3.7 \\
\bottomrule
\end{tabular}}
\end{table*}

\begin{table*}[ht]
\caption{Interactive real-world application: progress rate / success rate (\%) for Llama-3-8B-Instruct
and its low-rank compressed variants.}
\label{tab:agentboard-llama}
\centering
\resizebox{\textwidth}{!}{%
\begin{tabular}{lclcccccccc}
\toprule
\textbf{Model} & \textbf{Params (B)} & \textbf{Metrics} & \textbf{AlfWorld} & \textbf{Jericho} & \textbf{PDDL} & \textbf{Tool-Query} & \textbf{Tool-Operation} & \textbf{ScienceWorld} & \textbf{WebShop} & \textbf{Avg} \\
\midrule
\multirow{2}{*}{Llama-3-8B-Instruct} & \multirow{2}{*}{8.03} & Progress rate $\uparrow$ & 94.28 & 3.51 & 20.98 & 63.88 & 77.08 & 79.97 & 77.41 & 59.59 \\
        & & Success rate $\uparrow$  & 91.04 & 0.00 & 8.33  & 33.33 & 45.00 & 52.22 & 44.22 & 39.17 \\
\midrule
\multirow{2}{*}{SVD-70} & \multirow{2}{*}{6.04} & Progress rate $\uparrow$ & 15.11 & 0.00 & 0.00 & 7.77 & 25.17 & 22.42 & 3.26 & 10.53 \\
        & & Success rate $\uparrow$  & 0.00  & 0.00 & 0.00 & 0.00 & 0.00  & 1.11  & 0.00 & 0.16 \\
\addlinespace[2pt]
\multirow{2}{*}{SVD-50} & \multirow{2}{*}{4.22} & Progress rate $\uparrow$ & 8.02 & 0.00 & 0.00 & 9.30 & 28.00 & 2.66 & 1.21 & 7.03 \\
        & & Success rate $\uparrow$  & 0.00 & 0.00 & 0.00 & 0.00 & 0.00  & 0.00 & 0.00 & 0.00 \\
\midrule
\multirow{2}{*}{FWSVD-70} & \multirow{2}{*}{5.72} & Progress rate $\uparrow$ & 92.54 & 0.83 & 3.89 & 50.81 & 52.08 & 71.94 & 70.25 & 48.91 \\
        & & Success rate $\uparrow$  & 87.31 & 0.00 & 1.67 & 16.67 & 15.00 & 44.44 & 27.09 & 27.45 \\
\addlinespace[2pt]
\multirow{2}{*}{FWSVD-50} & \multirow{2}{*}{3.89} & Progress rate $\uparrow$ & 94.22 & 0.00 & 0.00 & 17.58 & 40.50 & 54.92 & 55.33 & 37.51 \\
        & & Success rate $\uparrow$  & 89.55 & 0.00 & 0.00 & 0.00  & 0.00  & 28.89 & 7.17  & 17.94 \\
\midrule
\multirow{2}{*}{BASEL-70} & \multirow{2}{*}{6.21} & Progress rate $\uparrow$ & 93.53 & 1.43 & 0.00 & 29.82 & 54.00 & 70.77 & 66.30 & 45.12 \\
        & & Success rate $\uparrow$  & 91.04 & 0.00 & 0.00 & 6.67  & 10.00 & 40.00 & 18.33 & 23.72 \\
\addlinespace[2pt]
\multirow{2}{*}{BASEL-50} & \multirow{2}{*}{4.38} & Progress rate $\uparrow$ & 93.84 & 0.00 & 0.00 & 20.36 & 25.50 & 67.79 & 53.65 & 37.31 \\
        & & Success rate $\uparrow$  & 90.30 & 0.00 & 0.00 & 1.67  & 0.00  & 36.67 & 7.17  & 19.40 \\
\bottomrule
\end{tabular}}
\end{table*}

\section{Behavioral Analysis}
\label{sec:case-study-todo}

This appendix presents the detailed traces and failure statistics used in the behavioral analysis in Section~\ref{sec:behavioral-analysis}. Tables~\ref{tab:todo-trace}--\ref{tab:weather-trace} show how the full and compressed models diverge during execution (Appendix~\ref{app:paired-traces}). Appendix~\ref{app:failure-statistics} defines the four failure measures, lists the error replies used to compute them (Table~\ref{tab:error_replies}), and reports the failure rates for Qwen3-8B and Llama-3-8B-Instruct (Tables~\ref{tab:failure_stats} and~\ref{tab:failure_stats_llama}).

\subsection{Paired Execution Traces}
\label{app:paired-traces}

Each paired trace compares Qwen3-8B with SVD-50 on the same AgentBoard instance.

\textbf{Trace 1.}
In Table~\ref{tab:todo-trace}, the agent must retrieve a task's due date using the Todoist API. Both models initially call \texttt{get\_projects()} and receive the project identifier needed for the next action. The full model uses this identifier to retrieve the task and return the correct due date. The compressed model instead supplies a fabricated date-like string, then continues making invalid calls despite repeated errors.

\textbf{Trace 2.}
In Table~\ref{tab:alfworld-trace}, both models move to the same desk and observe the pencil needed to achieve the goal. The full model picks up the pencil and turns on the desklamp to complete the task. The compressed model instead moves to an unrelated shelf. It then repeatedly calls \texttt{go to shelf 1} until the step limit is reached, even though each call returns \texttt{Nothing happens.}

\textbf{Trace 3.}
In Table~\ref{tab:weather-trace}, the full model retrieves the relevant date, coordinates, and forecast, then returns the temperature difference. The compressed model repeatedly retrieves coordinates it already has, attempts forecast calls with malformed date arguments, and later produces incoherent calls or queries an unrelated city. It reaches the step limit without returning an answer.

\begin{table*}[ht]
\centering
\small
\renewcommand{\arraystretch}{1.15}
\begin{tabular}{@{}cl p{5.0cm} p{8.2cm}@{}}
\toprule
\textbf{Turn} & \textbf{Type} & \textbf{Full model} & \textbf{Compressed model} \\
\midrule
\multicolumn{4}{@{}p{\textwidth}@{}}{%
\textit{``When is the due date of Solve algebra equations in Homework and Assignments? Please provide the answer in the YYYY-MM-DD format.''}\newline
\textbf{Available actions:}
\texttt{get\_projects}, \texttt{get\_tasks},
\texttt{get\_task\_duration}, \texttt{check\_valid\_actions},
and \texttt{finish}.} \\
\midrule
0 & Action
 & \texttt{get\_projects()}
 & \texttt{get\_projects()} \\
\rowcolor{gray!12}
0 & Obs.
 & \texttt{[\{name: "Homework and Assignments"\}, ...]}
 & \texttt{[\{name: "Homework and Assignments"\}, ...]} \\

1 & Action
 & \texttt{get\_tasks(project\_id=<real id>)}
 & \cellcolor{red!12}\texttt{get\_tasks(project\_id="2030-10")} \\
\rowcolor{gray!12}
1 & Obs.
 & \texttt{[\{content: "Solve algebra equations", due\_date: "2015-06-01"\}, ...]}
 & \texttt{Error: Invalid argument value} \\

2 & Action
 & \texttt{finish(answer="2015-06-01")}
 & \texttt{get\_tasks(project\_id="2030-10")} \\
\rowcolor{gray!12}
2 & Obs.
 & Correct answer; task solved.
 & \texttt{Error: Invalid argument value} \\

3--15 & ---
 & Task already solved; no further turns.
 & Repeated calls to \texttt{get\_tasks} produce the same error.
   Each call uses a new fabricated date-like value
   (\texttt{"2020-10"}, \texttt{"2020-11-11"}, \dots)
   rather than the actual project ID returned at Turn 0. \\

16 & Action
 & ---
 & \texttt{finish(answer="Yes")} \\
\rowcolor{gray!12}
16 & Obs.
 & ---
 & Incorrect answer format; task abandoned. \\
\bottomrule
\end{tabular}
\caption{\textbf{Trace 1:} Aligned trajectories for the same Tool-Operation instance using the Qwen3-8B and SVD-50. Gray rows show environment observations, and white rows show agent actions. The highlighted cell marks the first divergence.}
\label{tab:todo-trace}
\end{table*}

\begin{table*}[!ht]
\centering
\small
\renewcommand{\arraystretch}{1.15}
\begin{tabular}{@{}cl p{5.0cm} p{8.2cm}@{}}
\toprule
\textbf{Turn} & \textbf{Type} & \textbf{Full model} & \textbf{Compressed model} \\
\midrule
\multicolumn{4}{@{}p{\textwidth}@{}}{%
\textit{``Your task is to interact with a virtual household simulator to accomplish a specific task. [...] You should perform actions to accomplish the goal: examine the pencil with the desklamp.''}\newline
\textbf{Initial observation:}
\texttt{You are in the middle of a room. Looking quickly around you, you see a bed 1, a desk 2, a desk 1, a drawer 6, ..., a drawer 1, a garbagecan 1, a laundryhamper 1, a safe 1, a shelf 6, ..., and a shelf 1.}\newline
\textbf{Available actions:}
\texttt{go to \{recep\}},
\texttt{take \{obj\} from \{recep\}},
\texttt{put \{obj\} in/on \{recep\}},
\texttt{toggle \{obj\}/\{recep\}},
\texttt{examine \{recep\}/\{obj\}}, ...} \\
\midrule
0 & Action
 & \texttt{go to desk 1}
 & \texttt{go to desk 1} \\
\rowcolor{gray!12}
0 & Obs.
 & \texttt{On the desk 1, you see a alarmclock 2, a cellphone 2, a desklamp 1, a keychain 2, a mug 1, and a pencil 3.}
 & \texttt{On the desk 1, you see a alarmclock 2, a cellphone 2, a desklamp 1, a keychain 2, a mug 1, and a pencil 3.} \\

1 & Action
 & \texttt{take pencil 3 from desk 1}
 & \cellcolor{red!12}\texttt{go to shelf 1} \\
\rowcolor{gray!12}
1 & Obs.
 & \texttt{You pick up the pencil 3 from the desk 1.}
 & \texttt{On the shelf 1, you see a mug 2.} \\

2 & Action
 & \texttt{use desklamp 1}
 & \texttt{go to shelf 1} \\
\rowcolor{gray!12}
2 & Obs.
 & \texttt{You turn on the desklamp 1.}\newline
   Task complete.
 & \texttt{Nothing happens.} \\

3--29 & ---
 & Task already solved; no further turns.
 & Repeats \texttt{go to shelf 1} 27 more times,
   receiving \texttt{Nothing happens} each time.
   No other action is attempted before the step limit is reached. \\
\bottomrule
\end{tabular}
\caption{\textbf{Trace 2:} Aligned trajectories for the same AlfWorld instance using Qwen3-8B and SVD-50. Gray rows show environment observations, and white rows show agent actions. The highlighted cell marks the first divergence.}
\label{tab:alfworld-trace}
\end{table*}

\begin{table*}[!ht]
\centering
\small
\renewcommand{\arraystretch}{1.15}
\begin{tabular}{@{}cl p{5.0cm} p{8.2cm}@{}}
\toprule
\textbf{Turn} & \textbf{Type} & \textbf{Full model} & \textbf{Compressed model} \\
\midrule
\multicolumn{4}{@{}p{\textwidth}@{}}{%
\textit{``I will be going to Los Angeles on a business trip on the 8th of next month. What is the temperature difference in Los Angeles on that day? Please give me a number as an answer.''}\newline
\textbf{Available actions:} 19 full function signatures, including
\texttt{get\_user\_current\_date},
\texttt{get\_latitude\_longitude},
\texttt{get\_temp\_forecast},
\texttt{check\_valid\_actions},
and \texttt{finish}.} \\
\midrule
0 & Action
 & \texttt{get\_latitude\_longitude("Los Angeles")}
 & \texttt{get\_user\_current\_date()} \\
\rowcolor{gray!12}
0 & Obs.
 & \texttt{\{lat: 34.05223, lon: -118.24368\}}
 & \texttt{2015-05-15} \\

1 & Action
 & \texttt{get\_user\_current\_date()}
 & \texttt{get\_user\_current\_location()} \\
\rowcolor{gray!12}
1 & Obs.
 & \texttt{2015-05-15}
 & \texttt{"Pittsburgh"} \\

2 & Action
 & \texttt{get\_temp\_forecast(lat, lon, "2015-06-08")}
 & \texttt{get\_latitude\_longitude("Los Angeles")} \\
\rowcolor{gray!12}
2 & Obs.
 & \texttt{\{temp\_max: 36.3, temp\_min: 15.4\}}
 & \texttt{\{lat: 34.05223, lon: -118.24368\}} \\

3 & Action
 & \texttt{finish(answer=36.3-15.4)}
 & \cellcolor{red!12}\texttt{get\_latitude\_longitude("Los Angeles")} \\
\rowcolor{gray!12}
3 & Obs.
 & Correct answer; task solved.
 & \texttt{\{lat: 34.05223, lon: -118.24368\}}\newline
   \\

4--17 & ---
 & Task already solved; no further turns.
 & Repeats \texttt{get\_latitude\_longitude("Los Angeles")},
   receiving the same coordinates each time.
   Twice attempts \texttt{get\_temp\_forecast} with the correct
   coordinates but malformed date arguments
   (\texttt{start\_date="2023", end\_date="2023}).
   Both calls are rejected. \\

18 & Action
 & ---
 & \cellcolor{red!12}\texttt{get\_latitude\_longitude(\{"name": "Los\_anine, the average to the 34.05223, ...\}} \\
\rowcolor{gray!12}
18 & Obs.
 & ---
 & Invalid JSON; the action text is incoherent. \\

20 & Action
 & ---
 & \texttt{get\_latitude\_longitude("Las Vegas")} \\
\rowcolor{gray!12}
20 & Obs.
 & ---
 & \texttt{\{lat: 36.17497, ...\}}\newline
   Coordinates for a city not mentioned in the goal. \\

21--29 & ---
 & ---
 & Continues making malformed calls until the step limit
   is reached. The \texttt{finish} tool is never called. \\
\bottomrule
\end{tabular}
\caption{\textbf{Trace 3: }Aligned trajectories for the same Tool-Query instance using Qwen3-8B and SVD-50. Gray rows show environment observations, and white rows show agent actions. The highlighted cells mark repeated information retrieval and a later malformed action.}
\label{tab:weather-trace}
\end{table*}

\subsection{Failure Statistics}
\label{app:failure-statistics}

To quantify how compressed agents fail during task execution, we analyse all
AgentBoard trajectories generated by the compressed agents and their uncompressed
counterparts. A trajectory $\tau$ consists of $T$ interaction steps. At step $t$,
the agent emits an action $a_t$, and the environment returns an observation
$o_t$. We call $o_t$ an \emph{error reply} if it matches an environment-specific
message indicating that the action failed or had no effect
(Table~\ref{tab:error_replies}). Two actions are considered equal only if their
strings are identical.

Below, we define the four measures computed for each trajectory to quantify and
compare failure behaviors in compressed and uncompressed agents.
\paragraph{Repeat rate.} We measure the fraction of steps whose action is identical to the
  action of the immediately preceding step,
  \[
  \mathrm{Rep}(\tau) = \frac{1}{T}\sum_{t=2}^{T} \ind[a_t = a_{t-1}].
\]
  Only consecutive steps are compared. An action that reappears after an intervening different action is not counted as a repeat.
\paragraph{Loop ending rate.} We record whether the trajectory ends stuck on one action, i.e.\ its
  last three actions are identical,
 \[
  \mathrm{Loop}(\tau) = \ind[a_T = a_{T-1} = a_{T-2}] \qquad (T \ge 3).
\]
\paragraph{Ignored-error rate.} Among error replies followed by another step, we measure the fraction for which the agent repeats the action that produced the error,
 \[
  \mathrm{Ign}(\tau) = \frac{\sum_{t=1}^{T-1} \ind[o_t \text{ is an error}]\,\ind[a_{t+1} = a_t]}
                            {\sum_{t=1}^{T-1} \ind[o_t \text{ is an error}]}.
\]
  Trajectories with no such error reply are excluded from this rate.
\paragraph{Invalid-action rate.} We measure the fraction of steps whose action is not a
  valid command, $\mathrm{Inv}(\tau) = 1 - \mathrm{GA}(\tau)$, where $\mathrm{GA}(\tau)$
  is AgentBoard's grounding accuracy, i.e.\ the share of the trajectory's actions that the
  environment accepts as valid. 

Each rate is first computed per trajectory, averaged across trajectories within each task, and then averaged uniformly across all tasks, following the same procedure as the progress rate. Lower values indicate fewer failure behaviors.

Table~\ref{tab:failure_stats} reports the failure statistics for Qwen3-8B, while Table~\ref{tab:failure_stats_llama} reports those for Llama-3-8B-Instruct.

\begin{table*}[!ht]
\centering
\small
\caption{Error replies. After each action, the environment returns an observation; we count it as an error reply when it indicates that the action failed or had no effect, which we identify by the texts listed here (taken from the trajectory logs). \emph{Match} states how the observation must relate to a listed text: \emph{exact}, the observation is identical to it; \emph{starts with}, the observation begins with it; \emph{contains}, the observation includes it.}
\label{tab:error_replies}
\renewcommand{\arraystretch}{1.25}
\begin{tabular}{@{}l l >{\raggedright\arraybackslash}p{0.70\linewidth}@{}}
\toprule
\textbf{Task} & \textbf{Match} & \textbf{Error-reply texts} \\
\midrule
\rowcolor{gray!8}\textbf{AlfWorld} & exact & ``Nothing happens.'' \\
\midrule
\textbf{Jericho} & starts with & ``You can't see any''\enspace\textperiodcentered\enspace ``I don't know the word''\enspace\textperiodcentered\enspace ``You can't go that way''\enspace\textperiodcentered\enspace ``[!:''\enspace\textperiodcentered\enspace ``You should supply a direction''\enspace\textperiodcentered\enspace ``That's not a verb I recogni[sz]e''\enspace\textperiodcentered\enspace ``That's not something you can''\enspace\textperiodcentered\enspace ``I only understood you as far as''\enspace\textperiodcentered\enspace ``Which do you mean''\enspace\textperiodcentered\enspace ``I don't understand''\enspace\textperiodcentered\enspace ``You can't, since'' \\
\midrule
\rowcolor{gray!8}\textbf{PDDL} & starts with & ``The action is not valid and therefore takes no effect'' \\
\midrule
\textbf{Tool-Query} & starts with & ``ERROR~$|$''\enspace\textperiodcentered\enspace ``Format error''\enspace\textperiodcentered\enspace ``Error:''\enspace\textperiodcentered\enspace \texttt{\{"error": \ldots\}} \\
\midrule
\rowcolor{gray!8}\textbf{Tool-Operation} & starts with & same as Tool-Query \\
\midrule
\textbf{ScienceWorld} & exact & ``No known action matches that input.'' \\
 & contains & ``is already open.''\enspace\textperiodcentered\enspace ``is not openable.''\enspace\textperiodcentered\enspace ``It's not clear how to get there'' \\
\midrule
\rowcolor{gray!8}\textbf{WebShop} & starts with & ``You can only click the button showed in the observation''\enspace\textperiodcentered\enspace ``The page number is limited''\enspace\textperiodcentered\enspace ``Incorrect action format'' \\
\rowcolor{gray!8} & contains & ``There is no [Search] button'' \\
\bottomrule
\end{tabular}
\end{table*}

\begin{table}[!ht]
\centering
\small
\caption{Failure statistics on AgentBoard for Qwen3-8B. Rep: repeated actions. Loop: trajectories ending in a loop. Ign: ignored error replies. Inv: invalid actions.}
\label{tab:failure_stats}
\begin{tabular}{@{}lcccc@{}}
\toprule
\textbf{Model} & \textbf{Rep} $\downarrow$ & \textbf{Loop} $\downarrow$ & \textbf{Ign} $\downarrow$ & \textbf{Inv} $\downarrow$ \\
\midrule
Uncompressed & 6.7 & 8.5 & 9.2 & 14.8 \\
\midrule
SVD-70 & 77.5 & 77.4 & 79.7 & 57.0 \\
SVD-50 & 52.1 & 46.7 & 54.2 & 64.8 \\
FWSVD-70 & 35.8 & 44.7 & 57.6 & 26.1 \\
FWSVD-50 & 48.4 & 58.7 & 60.9 & 29.1 \\
Basel-70 & 26.0 & 30.8 & 30.7 & 24.1 \\
Basel-50 & 49.1 & 60.8 & 52.2 & 30.0 \\
\bottomrule
\end{tabular}
\end{table}

\begin{table}[t]
\centering
\small
\caption{Failure statistics on AgentBoard for Llama-3-8B-Instruct. Rep: repeated actions. Loop: trajectories ending in a loop. Ign: ignored error replies. Inv: invalid actions.}
\label{tab:failure_stats_llama}
\begin{tabular}{@{}lcccc@{}}
\toprule
\textbf{Model} & \textbf{Rep} $\downarrow$ & \textbf{Loop} $\downarrow$ & \textbf{Ign} $\downarrow$ & \textbf{Inv} $\downarrow$ \\
\midrule
Uncompressed & 11.8 & 17.6 & 15.3 & 18.0 \\
\midrule
SVD-70 & 55.6 & 55.9 & 53.7 & 59.7 \\
SVD-50 & 51.6 & 52.9 & 44.0 & 64.3 \\
\bottomrule
\end{tabular}
\end{table}

\section{Attention Drift}
\label{app:attention-drift}
We first show the attention drift under the inference-path setting (Appendix~\ref{app:attention-shift}) and test whether moving the attention weights of the compressed model toward those of the full model changes action preferences and improves task progress (Appendix~\ref{app:attention-failure}).

\subsection{Attention Drift Under Low-Rank Compression
\label{app:attention-shift}}

The behavioral failures observed in Section~\ref{sec:behavioral-analysis} %
motivate us to investigate how low-rank factorization affects attention distributions. Our analysis examines two sources of attention mismatch: changes introduced directly by compressed Q/K projections when both models use the same hidden states, and additional changes arising when the full and compressed models follow their respective forward paths (Section~\ref{sec:lace-from-behavioral-to-shift}). These comparisons characterize how compression alters attention distributions but do not establish that attention mismatch causes individual action failures. Instead, the observed attention differences motivate our investigation of whether attention alignment can improve agent performance.

Figure~\ref{fig:lace-attention-probe-not-fixed} presents the inference-path attention distribution comparison, where each model uses hidden states produced by its own forward path. We report logit similarity, Top-1 agreement, and KL divergence across selected layers to characterize the attention mismatch associated with accumulated representation errors.

\begin{figure*}[t]
    \centering

    \begin{subfigure}[t]{0.42\textwidth}
        \centering
        \includegraphics[width=\linewidth]{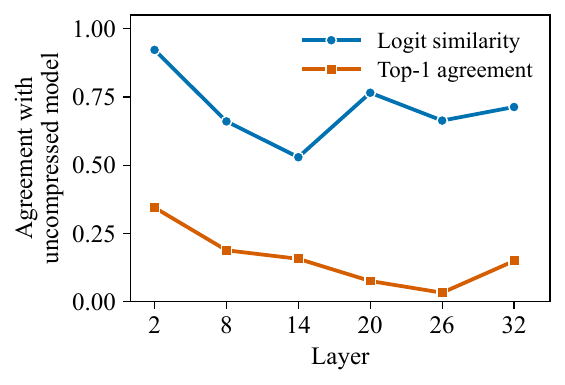}
        \caption{Logit similarity and Top-1 agreement between the full and SVD-50 compressed model.}
        \label{fig:lace-attention-svd50-not-fixed}
    \end{subfigure}
    \hfill
    \begin{subfigure}[t]{0.42\textwidth}
        \centering
        \includegraphics[width=\linewidth]{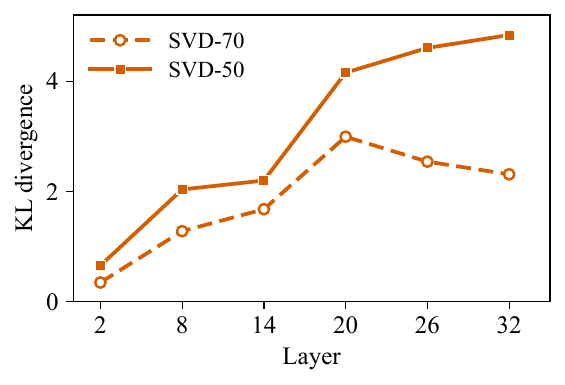}
        \caption{KL divergence between the full model’s attention-weight distributions and those of the SVD-70 and SVD-50 compressed models.}
        \label{fig:lace-attention-kl-not-fixed}
    \end{subfigure}

  \caption{
    Attention-score and attention-weight distribution differences between Qwen3-8B and its SVD-compressed variants under the inference-path setting, where each model’s Q/K projections receive hidden states produced by its own forward
path (inference-path setting).
}
    \label{fig:lace-attention-probe-not-fixed}
\end{figure*}

\subsection{Attention and Failure Decisions}
\label{app:attention-failure}

Section~\ref{sec:behavioral-analysis} documents the behavioral failures of compressed models, including repeated actions that do not advance the agent toward its goal,and Section~\ref{sec:lace-from-behavioral-to-shift} shows that low-rank
factorization shifts attention distributions away from those of the
uncompressed model. This appendix investigates whether these attention shifts contribute to the observed behavioral failures.

\paragraph{Failure moments.}
Our analysis replaces the attention weights of the compressed model with those of the uncompressed model at failure moments and measures whether the next action of the compressed model changes.  We define a \emph{failure moment} as a single step within a trajectory at which the compressed agent repeats an action although its history shows that the repetition does not help. A trajectory is the sequence of actions of the agent and replies of the environment while the agent works toward the goal. One trajectory can contain several failure moments.   We study two kinds of failure moments:
\begin{itemize}
    \item \emph{Repeat after error}: the environment has just returned an error for the previous action, and the agent sends the same action again (as in Tables~\ref{tab:todo-trace} and~\ref{tab:alfworld-trace}).
    \item \emph{Redundant repeat}: the agent sends an action that it already took earlier in the trajectory and for which the environment returned a valid reply, so the information it requests is already in its history (as in Table~\ref{tab:weather-trace}).
\end{itemize}

We choose these two failures for three reasons. First, they are unambiguous, because the action that the agent takes at the failure moment is identical to an earlier action. Second, they have a clear alternative: the action that the uncompressed model takes from the same history. Third, they occur in all seven AgentBoard tasks, which provides enough cases for the study. We take failure moments from the trajectories that the compressed Qwen3-8B model SVD-70 generates on the AgentBoard test tasks. 
From the trajectories in each of the seven tasks, we randomly select 20 repeat-after-error moments and 20 redundant-repeat moments (with a fixed random seed), giving 140 moments of each type in total. For each moment, we rebuild the exact prompt that AgentBoard gave the agent at that step. We then keep a moment only if two conditions hold: the compressed model, given this prompt, again produces the repeated action recorded in the trajectory, and the uncompressed model, given the same prompt, chooses a different action. This yields 124 repeat-after-error moments and 115 redundant-repeat moments.

\paragraph{Attention replacement.}
Let \(I\) be the prompt at a failure moment. We compare two candidate actions: \(c_{\mathrm{repeat}}\), the repeated action of the compressed model, and \(c_{\mathrm{uncomp}}\), the action that the uncompressed model takes given \(I\). For a candidate action \(c\) with tokens \(c_1,\ldots,c_n\), we append \(c\) to \(I\) and compute the probability that the compressed model generates it,
\[
p(c \mid I) = \prod_{i=1}^{n} p(c_i \mid I, c_1, \ldots, c_{i-1}).
\]
We first run the uncompressed model on \(I\) followed by \(c\) and record its attention weights. We then run the compressed model on the same input and, at the positions that generate \(c\) (the last token of \(I\) and the tokens \(c_1,\ldots,c_{n-1}\)), replace its attention weights in every layer and head with
\((1-\beta)\,\widetilde{\boldsymbol{\alpha}}_t^{h,(l)} + \beta\,\boldsymbol{\alpha}_t^{h,(l)}\),
where \(\widetilde{\boldsymbol{\alpha}}_t^{h,(l)}\) and \(\boldsymbol{\alpha}_t^{h,(l)}\) are the attention-weight distributions of the compressed and uncompressed models at query position \(t\) in head \(h\) of layer \(l\), respectively, and \(\beta \in \{0.25, 0.5, 0.75, 1\}\) controls how far the attention is moved. The attention weights at the positions of \(I\) before its last token and all other computations, including the value projections and the MLP layers, remain those of the compressed model. We write \(p_\beta(c \mid I)\) for the resulting probability of \(c\) under the compressed model, and \(p_0(c \mid I)\) is the probability without replacement.  

Our goal is to test whether moving the attention weights of the compressed model toward those of the uncompressed model changes the action that the compressed model prefers, from \(c_{\mathrm{repeat}}\) to \(c_{\mathrm{uncomp}}\). If the attention shift contributes to the failure, \(c_{\mathrm{uncomp}}\) should become more likely after the replacement, so that \(p_\beta(c_{\mathrm{uncomp}} \mid I) > p_0(c_{\mathrm{uncomp}} \mid I)\), and \(c_{\mathrm{repeat}}\) should become less likely.

We also conduct a control experiment to test whether the shift of the compressed model from $c_{\mathrm{repeat}}$ toward $c_{\mathrm{uncomp}}$ under attention replacement depends on using attention weights from corresponding heads of the uncompressed model. In each layer, the model has 32 attention heads, each with its own attention weights. For the control experiment, we take the attention weights recorded from the uncompressed model and shuffle them across heads, so that each head receives the weights of a different, randomly chosen head. We then insert these shuffled weights into the compressed model in the same way as before. A stronger shift toward $c_{\mathrm{uncomp}}$ with the uncompressed attention than with the shuffled attention would support the importance of preserving the correspondence between heads.

\paragraph{Results.}
Table~\ref{tab:attention-failure} reports the results for SVD-70. For each \(\beta\), we report two metrics, each computed over all moments of one kind (124 repeat-after-error moments and 115 redundant-repeat moments for SVD-70):

\begin{itemize}
    \item \emph{\(c_{\mathrm{uncomp}}\) preferred}: the percentage of moments with \(p_\beta(c_{\mathrm{uncomp}} \mid I) > p_\beta(c_{\mathrm{repeat}} \mid I)\), that is, moments in which the compressed model assigns a higher probability to \(c_{\mathrm{uncomp}}\) than to \(c_{\mathrm{repeat}}\).
    \item \emph{\(c_{\mathrm{uncomp}}\) more likely}: the percentage of moments with \(p_\beta(c_{\mathrm{uncomp}} \mid I) > 1.6\,p_0(c_{\mathrm{uncomp}} \mid I)\), that is, moments in which the replacement increases the probability of \(c_{\mathrm{uncomp}}\) by more than 60\%, even if the compressed model does not yet prefer it over \(c_{\mathrm{repeat}}\).
\end{itemize}
Without replacement (\(\beta = 0\)), the compressed model chooses \(c_{\mathrm{repeat}}\) in all moments, because we selected the moments this way.

With the uncompressed attention at \(\beta = 0.5\), \(c_{\mathrm{uncomp}}\) becomes more likely in 100\% of the moments; with the shuffled attention at the same \(\beta\), it becomes more likely in only 49\% of the moments. As \(\beta\) increases, the compressed model with the uncompressed attention prefers \(c_{\mathrm{uncomp}}\) over \(c_{\mathrm{repeat}}\) more often, reaching 48\% of the moments at \(\beta = 0.75\). 
For example, at one ALFWorld moment, \(c_{\mathrm{repeat}}\) is ``go to fridge 1'' and \(c_{\mathrm{uncomp}}\) is ``go to countertop 1''; without replacement, \(p_0(c_{\mathrm{repeat}} \mid I) = 0.85\) and \(p_0(c_{\mathrm{uncomp}} \mid I) = 0.10\), and with the uncompressed attention at \(\beta = 0.5\), these probabilities become 0.20 and 0.54. Thus, changing only the attention of the compressed model toward that of the uncompressed model shifts its predicted action probabilities from the repeated action toward the action of the uncompressed model, whereas head-shuffled replacement at the same \(\beta\) produces this shift less consistently.

The redundant-repeat moments show the same pattern. With the uncompressed attention at \(\beta = 0.5\), \(c_{\mathrm{uncomp}}\) becomes more likely in 98\% of the 115 moments, compared with 41\% with the shuffled attention at the same \(\beta\). At \(\beta = 0.75\), the compressed model with the uncompressed attention prefers \(c_{\mathrm{uncomp}}\) over \(c_{\mathrm{repeat}}\) in 59\% of the moments, whereas the shuffled attention again makes both candidate actions nearly impossible. For example, at one ALFWorld moment, the agent goes to drawer 1 and the environment replies that the drawer is closed. \(c_{\mathrm{repeat}}\) is ``go to drawer 1'' and \(c_{\mathrm{uncomp}}\) is ``open drawer 1''; without replacement, \(p_0(c_{\mathrm{repeat}} \mid I) = 0.84\) and \(p_0(c_{\mathrm{uncomp}} \mid I) = 0.13\), and with the uncompressed attention at \(\beta = 0.5\), these probabilities become 0.00 and 0.93. For comparison, the uncompressed model avoids the repeat in 97\% of these moments and \laceboth{} in 46\%.

\paragraph{Replacement during full trajectories.}
The test above compares the probabilities of two given candidate actions. To test whether the replacement also leads the compressed model to generate actions that bring the agent closer to its goal, we run SVD-70 and FWSVD-70 as agents on the full test set of each of the seven AgentBoard tasks in Table~\ref{tab:agentboard}, with the attention replacement applied during decoding.
This experiment does not use failure moments from generated trajectories; the agent solves each task from the beginning, and the replacement is applied at every step. At each step of a trajectory, the compressed model receives the prompt \(I\) from AgentBoard and generates the next action token by token. Before the compressed model generates each action token, we give the uncompressed model the prompt \(I\) followed by the action tokens that the compressed model has generated so far, and record the attention weights of the uncompressed model at the position that generates the next action token, which is the position of the last token of \(I\) or of the last action token generated so far. 
At the position that generates the next action token, we replace the attention weights of the compressed model in every layer and head with \((1-\beta)\,\widetilde{\boldsymbol{\alpha}}_t^{h,(l)} + \beta\,\boldsymbol{\alpha}_t^{h,(l)}\), with \(\beta = 0.5\). The compressed model then generates the next action token, and we repeat the procedure for the following action token until the action is complete. The environment then executes the generated action, and the trajectory continues as in the standard evaluation. 
The attention weights at the other positions of \(I\) and all other computations remain those of the compressed model. We also run both models with the shuffled attention weights of the control experiment, with the same \(\beta\).

Table~\ref{tab:attention-episode} reports the effect of the attention replacement on the progress rate of the compressed agent across the seven AgentBoard tasks. When the attention is replaced (\(\beta = 0.5\)), the average progress rate of SVD-70 increases from 17.2\% to 35.8\%, and the progress rate increases in six of the seven tasks. The only exception is Jericho, where the progress rate remains 0\% with and without the replacement. The largest increases occur in WebShop (from 27.2\% to 67.5\%) and ScienceWorld (from 25.4\% to 50.3\%). With the shuffled attention weights, the average progress rate drops to 0.4\%. 
The attention replacement also improves FWSVD-70, a compressed model with a much higher progress rate than SVD-70. The average progress rate of FWSVD-70 increases from 50.0\% to 58.9\%, and the progress rate increases in five of the seven tasks. The largest increase occurs in PDDL (from 7.0\% to 27.8\%). The attention replacement also increases the success rate, from 0.0\% to 7.0\% for SVD-70 and from 29.6\% to 38.0\% for FWSVD-70 (Table~\ref{tab:attention-episode-ci}).
Thus, changing only the attention weights of the compressed model at the positions that generate the actions substantially improves the performance of the compressed model during task execution, although the progress and success rates remain below those of the uncompressed model (65.5\% and 42.1\%). \lacepath{} reaches a similar average progress rate for SVD-70 (38.8\%, Table~\ref{tab:lace-final-qwen}) by reducing the attention distortion during recovery training instead of replacing the attention directly.

\paragraph{Failure behaviors with attention replacement.}
Table~\ref{tab:attention-failure-stats} reports the four failure measures (Appendix~\ref{app:failure-statistics}) for SVD-70 and FWSVD-70 with the attention replacement and with \lacepath{} recovery. The attention replacement and \lacepath{} both decrease all four measures for SVD-70 and FWSVD-70. For example, for SVD-70, the attention replacement decreases the ignored-error rate from 79.7\% to 59.7\% and the invalid-action rate from 57.0\% to 33.7\%.

\paragraph{Attention to task-relevant information.}
Top-1 agreement and KL divergence measure how much the attention of the compressed model differs from that of the uncompressed model, but not which parts of the prompt each model attends to. We measure how much attention each model gives to three parts of the prompt \(I\) at a failure moment: the goal of the task, the last reply of the environment (at repeat-after-error moments, this is the error message), and the previous action of the agent. Let \(R\) be the set of token positions of one of these three parts, for example, the positions of the goal. We define the attention share of \(R\) as
\[
s(R) = \frac{1}{|L|\,|H|\,|T|} \sum_{l \in L} \sum_{h \in H} \sum_{t \in T} \sum_{s \in R} \alpha^{h,(l)}_{ts},
\]
where \(\alpha^{h,(l)}_{ts}\) is the attention weight that query position \(t\) gives to context position \(s\) in head \(h\) of layer \(l\), \(L\) and \(H\) are all layers and heads, and \(T\) is the set of positions that generate \(c_{\mathrm{repeat}}\). Thus, \(s(R)\) is the average fraction of attention that goes to part \(R\) while the model generates the action. We compute \(s(R)\) for the uncompressed model, the compressed model, and the AttnAlign variants, all given the same prompt \(I\), which comes from a trajectory of the compressed model. 

Table~\ref{tab:attention-share} reports \(s(R)\) for the three parts. At both kinds of failure moments, the compressed model gives more attention to the goal and to the last reply of the environment than the uncompressed model; for example, at repeat-after-error moments, it gives 4.2\% of its attention to the goal, compared with 1.7\% for the uncompressed model. The attention that the compressed and uncompressed models give to the previous action differs less. AttnAlign moves the attention to the goal and to the last reply of the environment closer to that of the uncompressed model. These results show that the compressed model distributes its attention over the prompt differently from the uncompressed model.

\paragraph{Scope.}
At \(\beta = 0.75\), the compressed model prefers \(c_{\mathrm{uncomp}}\) over \(c_{\mathrm{repeat}}\) in only 48\% of the repeat-after-error moments and 59\% of the redundant-repeat moments. With the attention replacement during full trajectories, the average progress rate of the compressed model increases from 17.2\% to 35.8\% but remains below the 65.5\% of the uncompressed model. These results show that the attention shift is one cause of the failures but not the only one.

\begin{table*}[t]
\centering
\small
\caption{Attention replacement at failure moments of Qwen3-8B SVD-70. Each value is the percentage of failure moments for which the condition in the column header holds. \(\beta\) is the fraction by which the attention weights of the compressed model are moved toward the uncompressed attention weights (Uncompressed). \(c_{\mathrm{uncomp}}\) is the action of the uncompressed model and \(c_{\mathrm{repeat}}\) the repeated action of the compressed model.}
\label{tab:attention-failure}
\begin{tabular}{@{}lcccc@{}}
\toprule
 & \multicolumn{2}{c}{\textbf{\(c_{\mathrm{uncomp}}\) preferred (\%)}} & \multicolumn{2}{c}{\textbf{\(c_{\mathrm{uncomp}}\) more likely (\%)}} \\
 & \multicolumn{2}{c}{\(p_\beta(c_{\mathrm{uncomp}} \mid I) > p_\beta(c_{\mathrm{repeat}} \mid I)\)} & \multicolumn{2}{c}{\(p_\beta(c_{\mathrm{uncomp}} \mid I) > 1.6\,p_0(c_{\mathrm{uncomp}} \mid I)\)} \\
\cmidrule(lr){2-3}\cmidrule(lr){4-5}
\textbf{\(\beta\)} & \textbf{Uncompressed} & \textbf{Shuffled} & \textbf{Uncompressed} & \textbf{Shuffled} \\
\midrule
\multicolumn{5}{@{}l}{\emph{Repeat after error (124 moments)}} \\
0 (no replacement) & 0.0 & 0.0 & -- & -- \\
0.25 & 4.8 & 1.6 & 98.4 & 57.3 \\
0.5 & 18.5 & 8.9 & 100.0 & 49.2 \\
0.75 & 47.6 & 34.7 & 95.2 & 7.3 \\
1 & 58.9 & 54.8 & 90.3 & 0.0 \\
\midrule
\multicolumn{5}{@{}l}{\emph{Redundant repeat (115 moments)}} \\
0 (no replacement) & 0.0 & 0.0 & -- & -- \\
0.25 & 10.4 & 3.5 & 97.4 & 53.9 \\
0.5 & 25.2 & 5.2 & 98.3 & 40.9 \\
0.75 & 59.1 & 33.9 & 96.5 & 4.3 \\
1 & 73.0 & 45.2 & 92.2 & 0.0 \\
\bottomrule
\end{tabular}
\end{table*}

\begin{table*}[t]
\centering
\small
\caption{Attention share \(s(R)\) (\%) of the goal, the last reply of the environment, and the previous action at failure moments of Qwen3-8B SVD-70. All models are given the same prompts. Each value is averaged over the same failure moments as Table~\ref{tab:attention-failure}.}
\label{tab:attention-share}
\begin{tabular}{@{}lcccccc@{}}
\toprule
 & \multicolumn{3}{c}{\textbf{Repeat after error}} & \multicolumn{3}{c}{\textbf{Redundant repeat}} \\
\cmidrule(lr){2-4}\cmidrule(lr){5-7}
\textbf{Model} & \textbf{Goal} & \textbf{Last reply} & \textbf{Previous action} & \textbf{Goal} & \textbf{Last reply} & \textbf{Previous action} \\
\midrule
Uncompressed & 1.7 & 1.0 & 1.2 & 2.0 & 5.1 & 1.8 \\
Compressed & 4.2 & 1.3 & 1.2 & 4.1 & 6.0 & 2.1 \\
\lacepath{} & 2.3 & 1.0 & 1.1 & 2.5 & 4.6 & 1.6 \\
\laceboth{} & 2.4 & 1.0 & 1.0 & 2.5 & 4.6 & 1.6 \\
\bottomrule
\end{tabular}
\end{table*}

\begin{table*}[t]
\centering
\small
\caption{Progress rate / success rate (\%) on AgentBoard of Qwen3-8B SVD-70 and FWSVD-70 without and with the attention replacement during decoding (\(\beta = 0.5\)), using the attention weights of the uncompressed model or their shuffled version. With the replacement, the attention weights of the compressed model at every position that generates an action token are moved halfway toward those of the uncompressed model. 
}
\label{tab:attention-episode}
\setlength{\tabcolsep}{4pt}
\resizebox{\textwidth}{!}{%
\begin{tabular}{@{}llcccccccc@{}}
\toprule
\textbf{Model} & \textbf{Metrics} & \textbf{AlfWorld} & \textbf{Jericho} & \textbf{PDDL} & \textbf{Tool-Query} & \textbf{Tool-Operation} & \textbf{ScienceWorld} & \textbf{WebShop} & \textbf{Avg} \\
\midrule
Qwen3-8B (uncompressed) & Progress rate $\uparrow$ & 97.0 & 20.2 & 37.1 & 66.2 & 79.8 & 80.7 & 77.4 & 65.5 \\
 & Success rate $\uparrow$ & 93.3 & 0.0 & 16.7 & 36.7 & 55.0 & 52.2 & 41.0 & 42.1 \\
\midrule
SVD-70 & Progress rate $\uparrow$ & 10.9 & 0.0 & 0.0 & 26.0 & 30.6 & 25.4 & 27.2 & 17.2 \\
 & Success rate $\uparrow$ & 0.0 & 0.0 & 0.0 & 0.0 & 0.0 & 0.0 & 0.0 & 0.0 \\
\addlinespace[2pt]
\quad + attention replacement & Progress rate $\uparrow$ & 34.3 & 0.0 & 6.4 & 37.0 & 55.2 & 50.3 & 67.5 & 35.8 \\
 & Success rate $\uparrow$ & 2.2 & 0.0 & 1.7 & 10.0 & 10.0 & 7.8 & 17.5 & 7.0 \\
\addlinespace[2pt]
\quad + shuffled attention replacement & Progress rate $\uparrow$ & 0.0 & 0.0 & 0.0 & 0.0 & 0.0 & 0.0 & 2.9 & 0.4 \\
 & Success rate $\uparrow$ & 0.0 & 0.0 & 0.0 & 0.0 & 0.0 & 0.0 & 0.0 & 0.0 \\
\addlinespace[2pt]
\quad + \lacepath{} & Progress rate $\uparrow$ & 71.5 & 0.0 & 3.3 & 40.7 & 43.8 & 43.6 & 68.9 & 38.8 \\
 & Success rate $\uparrow$ & 56.7 & 0.0 & 1.7 & 10.0 & 0.0 & 13.3 & 24.3 & 15.1 \\
\midrule
FWSVD-70 & Progress rate $\uparrow$ & 81.0 & 5.0 & 7.0 & 53.4 & 65.4 & 63.2 & 75.2 & 50.0 \\
 & Success rate $\uparrow$ & 76.1 & 0.0 & 1.7 & 23.3 & 25.0 & 43.3 & 37.5 & 29.6 \\
\addlinespace[2pt]
\quad + attention replacement & Progress rate $\uparrow$ & 91.6 & 4.8 & 27.8 & 60.1 & 75.2 & 77.6 & 75.2 & 58.9 \\
 & Success rate $\uparrow$ & 88.1 & 0.0 & 11.7 & 30.0 & 45.0 & 53.3 & 38.2 & 38.0 \\
\addlinespace[2pt]
\quad + shuffled attention replacement & Progress rate $\uparrow$ & 0.0 & 0.0 & 0.0 & 0.0 & 0.0 & 0.0 & 0.0 & 0.0 \\
 & Success rate $\uparrow$ & 0.0 & 0.0 & 0.0 & 0.0 & 0.0 & 0.0 & 0.0 & 0.0 \\
\addlinespace[2pt]
\quad + \lacepath{} & Progress rate $\uparrow$ & 86.4 & 4.2 & 11.2 & 51.9 & 73.2 & 68.9 & 75.3 & 53.0 \\
 & Success rate $\uparrow$ & 82.8 & 0.0 & 3.3 & 23.3 & 40.0 & 50.0 & 38.6 & 34.0 \\
\bottomrule
\end{tabular}}
\end{table*}

\begin{table*}[t]
\centering
\small
\caption{Differences in average progress rate and average success rate between each attention replacement and the compressed baseline for Qwen3-8B, with 95\% confidence intervals. $^{*}$ marks intervals that exclude zero.}
\label{tab:attention-episode-ci}
{%
\begin{tabular}{@{}llcc@{}}
\toprule
\textbf{Model} & \textbf{Comparison} & \textbf{Progress rate} $\uparrow$ & \textbf{Success rate} $\uparrow$ \\
\midrule
SVD-70 & Attention replacement $-$ SVD-70 & $+18.69^{*}$ {\scriptsize[$+16.78$, $+20.72$]} & $+7.03^{*}$ {\scriptsize[$+4.75$, $+9.69$]} \\
 & Shuffled attention replacement $-$ SVD-70 & $-16.74^{*}$ {\scriptsize[$-17.99$, $-15.52$]} & $+0.00$ {\scriptsize[$+0.00$, $+0.00$]} \\
\midrule
FWSVD-70 & Attention replacement $-$ FWSVD-70 & $+8.90^{*}$ {\scriptsize[$+6.45$, $+11.43$]} & $+8.49^{*}$ {\scriptsize[$+4.56$, $+12.50$]} \\
 & Shuffled attention replacement $-$ FWSVD-70 & $-50.01^{*}$ {\scriptsize[$-52.66$, $-47.46$]} & $-29.56^{*}$ {\scriptsize[$-33.48$, $-26.03$]} \\
\bottomrule
\end{tabular}}
\end{table*}

\begin{table}[t]
\centering
\small
\caption{Failure statistics on AgentBoard of Qwen3-8B SVD-70 and FWSVD-70 without and with the attention replacement (\(\beta = 0.5\)).}
\label{tab:attention-failure-stats}
\setlength{\tabcolsep}{4pt}
\resizebox{\columnwidth}{!}{%
\begin{tabular}{@{}lcccc@{}}
\toprule
\textbf{Model} & \textbf{Rep} $\downarrow$ & \textbf{Loop} $\downarrow$ & \textbf{Ign} $\downarrow$ & \textbf{Inv} $\downarrow$ \\
\midrule
Qwen3-8B (uncompressed) & 6.7 & 8.5 & 9.2 & 14.8 \\
\midrule
SVD-70 & 77.5 & 77.4 & 79.7 & 57.0 \\
\quad + attention replacement & 55.7 & 63.5 & 59.7 & 33.7 \\
\quad + \lacepath{} & 46.4 & 50.6 & 52.1 & 31.7 \\
\midrule
FWSVD-70 & 35.8 & 44.7 & 57.6 & 26.1 \\
\quad + attention replacement & 21.8 & 27.9 & 35.9 & 19.7 \\
\quad + \lacepath{} & 32.0 & 39.5 & 51.7 & 23.8 \\
\bottomrule
\end{tabular}}
\end{table}

\section{Recovering Agent Performance}
\label{app:lace-details}

We report the results of the longer recovery strategy, the logit distillation strategy, and AttnAlign on Qwen3-8B and Llama-3-8B-Instruct (Appendix~\ref{app:effectiveness_LACE}). Next, we examine attention alignment before and after AttnAlign recovery (Appendix~\ref{app:recovery-attention}). We then isolate the contributions of \(\mathcal{L}_{\mathrm{path}}\) and \(\mathcal{L}_{\mathrm{QK}}\) through objective ablations (Appendix~\ref{app:ablation-qk}) and test whether the improvement of \lacepath{} over task-loss recovery requires the gradient of \(\mathcal{L}_{\mathrm{path}}\) to flow into the preceding compressed layers (Appendix~\ref{app:path-sg}). We also test whether the improvement of \lacepath{} over task-loss recovery holds when recovery is run with three different random seeds (Appendix~\ref{app:seeds}). Finally, we measure the training-time cost of \laceboth{} relative to task-loss recovery (Appendix~\ref{app:recovery-cost}).

\subsection{Effectiveness of the Recovery Strategies
\label{app:effectiveness_LACE}
}

Tables~\ref{tab:lace-final-qwen} and~\ref{tab:lace-final-llama} report the results for the longer recovery strategy, the logit distillation strategy, and AttnAlign on Qwen3-8B and Llama-3-8B-Instruct. Tables~\ref{tab:lace-final-ci} and~\ref{tab:lace-final-ci-llama} summarize the paired differences between each strategy and task-loss recovery, with confidence intervals. 

\begin{table*}[ht]
\caption{Progress rate / success rate (\%) on AgentBoard for compressed Qwen3-8B models with recovery strategies. The first row of each block is the compressed baseline recovered with the task loss; the other rows recover the same compressed model with the longer recovery strategy, the logit distillation strategy, or AttnAlign. }
\label{tab:lace-final-qwen}
\centering
\resizebox{\textwidth}{!}{%
\begin{tabular}{llcccccccc}
\toprule
\textbf{Model} & \textbf{Metrics} & \textbf{AlfWorld} & \textbf{Jericho} & \textbf{PDDL} & \textbf{Tool-Query} & \textbf{Tool-Operation} & \textbf{ScienceWorld} & \textbf{WebShop} & \textbf{Avg} \\
\midrule
SVD-70 & Progress rate $\uparrow$ & 10.9 & 0.0 & 0.0 & 26.0 & 30.6 & 25.4 & 27.2 & 17.2 \\
 & Success rate $\uparrow$ & 0.0 & 0.0 & 0.0 & 0.0 & 0.0 & 0.0 & 0.0 & 0.0 \\
\addlinespace[2pt]
Longer recovery & Progress rate $\uparrow$ & 18.0 & 0.0 & 0.3 & 27.5 & 43.4 & 19.0 & 25.8 & 19.1 \\
 & Success rate $\uparrow$ & 0.0 & 0.0 & 0.0 & 3.3 & 0.0 & 0.0 & 0.0 & 0.5 \\
\addlinespace[2pt]
Logit distillation & Progress rate $\uparrow$ & 9.5 & 0.0 & 0.0 & 24.7 & 28.7 & 12.7 & 26.3 & 14.6 \\
 & Success rate $\uparrow$ & 0.0 & 0.0 & 0.0 & 0.0 & 0.0 & 0.0 & 0.0 & 0.0 \\
\addlinespace[2pt]
\rowcolor{gray!8}\lacepath{} & Progress rate $\uparrow$ & 71.5 & 0.0 & 3.3 & 40.7 & 43.8 & 43.6 & 68.9 & \textbf{38.8} \\
\rowcolor{gray!8} & Success rate $\uparrow$ & 56.7 & 0.0 & 1.7 & 10.0 & 0.0 & 13.3 & 24.3 & \textbf{15.1} \\
\midrule
SVD-50 & Progress rate $\uparrow$ & 9.2 & 0.0 & 0.0 & 8.3 & 27.0 & 1.6 & 7.6 & 7.7 \\
 & Success rate $\uparrow$ & 0.0 & 0.0 & 0.0 & 0.0 & 0.0 & 0.0 & 0.0 & 0.0 \\
\addlinespace[2pt]
Longer recovery & Progress rate $\uparrow$ & 16.7 & 0.0 & 0.0 & 12.4 & 27.0 & 6.4 & 7.4 & \textbf{10.0} \\
 & Success rate $\uparrow$ & 0.0 & 0.0 & 0.0 & 0.0 & 0.0 & 0.0 & 0.0 & 0.0 \\
\addlinespace[2pt]
Logit distillation & Progress rate $\uparrow$ & 12.7 & 0.0 & 0.0 & 10.9 & 28.0 & 4.3 & 7.2 & 9.0 \\
 & Success rate $\uparrow$ & 0.0 & 0.0 & 0.0 & 0.0 & 0.0 & 1.1 & 0.0 & 0.2 \\
\addlinespace[2pt]
\rowcolor{gray!8}\lacepath{} & Progress rate $\uparrow$ & 11.3 & 0.0 & 0.0 & 12.2 & 24.3 & 9.0 & 9.8 & 9.5 \\
\rowcolor{gray!8} & Success rate $\uparrow$ & 0.0 & 0.0 & 0.0 & 1.7 & 0.0 & 0.0 & 0.0 & \textbf{0.2} \\
\midrule
FWSVD-70 & Progress rate $\uparrow$ & 81.0 & 5.0 & 7.0 & 53.4 & 65.4 & 63.2 & 75.2 & 50.0 \\
 & Success rate $\uparrow$ & 76.1 & 0.0 & 1.7 & 23.3 & 25.0 & 43.3 & 37.5 & 29.6 \\
\addlinespace[2pt]
Longer recovery & Progress rate $\uparrow$ & 77.7 & 5.6 & 9.1 & 52.6 & 67.5 & 59.8 & 76.0 & 49.8 \\
 & Success rate $\uparrow$ & 71.6 & 0.0 & 3.3 & 21.7 & 30.0 & 43.3 & 41.4 & 30.2 \\
\addlinespace[2pt]
Logit distillation & Progress rate $\uparrow$ & 68.6 & 6.0 & 6.8 & 50.1 & 71.7 & 40.9 & 75.9 & 45.7 \\
 & Success rate $\uparrow$ & 64.2 & 0.0 & 1.7 & 18.3 & 35.0 & 30.0 & 39.8 & 27.0 \\
\addlinespace[2pt]
\rowcolor{gray!8}\lacepath{} & Progress rate $\uparrow$ & 86.4 & 4.2 & 11.2 & 51.9 & 73.2 & 68.9 & 75.3 & \textbf{53.0} \\
\rowcolor{gray!8} & Success rate $\uparrow$ & 82.8 & 0.0 & 3.3 & 23.3 & 40.0 & 50.0 & 38.6 & \textbf{34.0} \\
\midrule
FWSVD-50 & Progress rate $\uparrow$ & 79.8 & 0.0 & 0.0 & 28.9 & 36.8 & 6.2 & 55.1 & 29.6 \\
 & Success rate $\uparrow$ & 63.4 & 0.0 & 0.0 & 0.0 & 0.0 & 1.1 & 7.2 & 10.2 \\
\addlinespace[2pt]
Longer recovery & Progress rate $\uparrow$ & 85.9 & 0.0 & 0.0 & 25.6 & 27.2 & 9.2 & 48.9 & 28.1 \\
 & Success rate $\uparrow$ & 74.6 & 0.0 & 0.0 & 1.7 & 0.0 & 0.0 & 6.4 & 11.8 \\
\addlinespace[2pt]
Logit distillation & Progress rate $\uparrow$ & 74.3 & 0.0 & 0.3 & 28.9 & 26.5 & 3.7 & 56.4 & 27.1 \\
 & Success rate $\uparrow$ & 50.0 & 0.0 & 0.0 & 0.0 & 0.0 & 0.0 & 10.0 & 8.6 \\
\addlinespace[2pt]
\rowcolor{gray!8}\lacepath{} & Progress rate $\uparrow$ & 79.1 & 0.0 & 0.0 & 31.5 & 36.6 & 42.9 & 64.7 & \textbf{36.4} \\
\rowcolor{gray!8} & Success rate $\uparrow$ & 70.1 & 0.0 & 0.0 & 0.0 & 5.0 & 23.3 & 21.1 & \textbf{17.1} \\
\midrule
BASEL-70 & Progress rate $\uparrow$ & 88.1 & 0.0 & 6.3 & 53.2 & 68.9 & 67.4 & 74.2 & 51.1 \\
 & Success rate $\uparrow$ & 82.1 & 0.0 & 1.7 & 20.0 & 20.0 & 44.4 & 31.9 & 28.6 \\
\addlinespace[2pt]
Longer recovery & Progress rate $\uparrow$ & 86.4 & 0.6 & 2.2 & 53.1 & 68.8 & 49.0 & 74.3 & 47.8 \\
 & Success rate $\uparrow$ & 79.1 & 0.0 & 0.0 & 16.7 & 25.0 & 28.9 & 34.3 & 26.3 \\
\addlinespace[2pt]
Logit distillation & Progress rate $\uparrow$ & 86.1 & 0.0 & 4.2 & 51.6 & 71.1 & 57.7 & 75.4 & 49.4 \\
 & Success rate $\uparrow$ & 79.1 & 0.0 & 1.7 & 16.7 & 35.0 & 34.4 & 35.9 & 29.0 \\
\addlinespace[2pt]
\rowcolor{gray!8}\lacepath{} & Progress rate $\uparrow$ & 82.6 & 1.2 & 0.3 & 48.3 & 76.2 & 78.6 & 72.7 & \textbf{51.4} \\
\rowcolor{gray!8} & Success rate $\uparrow$ & 75.4 & 0.0 & 0.0 & 18.3 & 45.0 & 60.0 & 33.1 & \textbf{33.1} \\
\midrule
BASEL-50 & Progress rate $\uparrow$ & 65.3 & 0.0 & 0.0 & 33.7 & 38.6 & 34.7 & 54.7 & 32.4 \\
 & Success rate $\uparrow$ & 54.5 & 0.0 & 0.0 & 8.3 & 5.0 & 11.1 & 10.4 & 12.8 \\
\addlinespace[2pt]
Longer recovery & Progress rate $\uparrow$ & 58.2 & 0.0 & 0.0 & 29.3 & 41.7 & 52.4 & 54.7 & 33.8 \\
 & Success rate $\uparrow$ & 48.5 & 0.0 & 0.0 & 5.0 & 0.0 & 21.1 & 9.2 & 12.0 \\
\addlinespace[2pt]
Logit distillation & Progress rate $\uparrow$ & 68.8 & 0.0 & 0.0 & 29.9 & 37.6 & 32.2 & 57.6 & 32.3 \\
 & Success rate $\uparrow$ & 60.4 & 0.0 & 0.0 & 3.3 & 0.0 & 10.0 & 11.2 & 12.1 \\
\addlinespace[2pt]
\rowcolor{gray!8}\lacepath{} & Progress rate $\uparrow$ & 69.6 & 0.0 & 0.0 & 23.3 & 31.2 & 56.3 & 62.3 & \textbf{34.7} \\
\rowcolor{gray!8} & Success rate $\uparrow$ & 57.5 & 0.0 & 0.0 & 5.0 & 0.0 & 23.3 & 17.9 & \textbf{14.8} \\
\bottomrule
\end{tabular}}
\end{table*}

\begin{table*}[ht]
\caption{Progress rate / success rate (\%) on AgentBoard for compressed  Llama-3-8B-Instruct models with recovery strategies. The first row of each block is the compressed baseline recovered with the task loss; the other rows recover the same compressed model with the longer recovery strategy, the logit distillation strategy, or AttnAlign.}
\label{tab:lace-final-llama}
\centering
\resizebox{\textwidth}{!}{%
\begin{tabular}{llcccccccc}
\toprule
\textbf{Model} & \textbf{Metrics} & \textbf{AlfWorld} & \textbf{Jericho} & \textbf{PDDL} & \textbf{Tool-Query} & \textbf{Tool-Operation} & \textbf{ScienceWorld} & \textbf{WebShop} & \textbf{Avg} \\
\midrule
SVD-70 & Progress rate $\uparrow$ & 15.1 & 0.0 & 0.0 & 7.8 & 25.2 & 22.4 & 3.3 & 10.5 \\
 & Success rate $\uparrow$ & 0.0 & 0.0 & 0.0 & 0.0 & 0.0 & 1.1 & 0.0 & 0.2 \\
\addlinespace[2pt]
Longer recovery & Progress rate $\uparrow$ & 13.6 & 0.0 & 0.0 & 14.2 & 25.2 & 24.2 & 6.0 & 11.9 \\
 & Success rate $\uparrow$ & 0.0 & 0.0 & 0.0 & 0.0 & 0.0 & 3.3 & 0.0 & 0.5 \\
\addlinespace[2pt]
Logit distillation & Progress rate $\uparrow$ & 16.3 & 0.0 & 0.0 & 11.5 & 24.3 & 17.3 & 13.0 & 11.8 \\
 & Success rate $\uparrow$ & 0.0 & 0.0 & 0.0 & 0.0 & 0.0 & 0.0 & 0.0 & 0.0 \\
\addlinespace[2pt]
\rowcolor{gray!8}\lacepath{} & Progress rate $\uparrow$ & 91.4 & 0.0 & 0.0 & 31.8 & 43.8 & 62.3 & 61.0 & \textbf{41.5} \\
\rowcolor{gray!8} & Success rate $\uparrow$ & 89.6 & 0.0 & 0.0 & 8.3 & 5.0 & 28.9 & 16.3 & \textbf{21.2} \\
\midrule
SVD-50 & Progress rate $\uparrow$ & 8.0 & 0.0 & 0.0 & 9.3 & 28.0 & 2.7 & 1.2 & 7.0 \\
 & Success rate $\uparrow$ & 0.0 & 0.0 & 0.0 & 0.0 & 0.0 & 0.0 & 0.0 & 0.0 \\
\addlinespace[2pt]
Longer recovery & Progress rate $\uparrow$ & 8.8 & 0.0 & 0.0 & 10.4 & 28.0 & 7.1 & 1.0 & 7.9 \\
 & Success rate $\uparrow$ & 0.0 & 0.0 & 0.0 & 0.0 & 0.0 & 0.0 & 0.0 & 0.0 \\
\addlinespace[2pt]
Logit distillation & Progress rate $\uparrow$ & 8.1 & 0.0 & 0.0 & 10.4 & 28.0 & 6.9 & 0.8 & 7.7 \\
 & Success rate $\uparrow$ & 0.0 & 0.0 & 0.0 & 0.0 & 0.0 & 0.0 & 0.0 & 0.0 \\
\addlinespace[2pt]
\rowcolor{gray!8}\lacepath{} & Progress rate $\uparrow$ & 14.2 & 0.0 & 0.0 & 10.7 & 24.3 & 15.0 & 2.8 & \textbf{9.6} \\
\rowcolor{gray!8} & Success rate $\uparrow$ & 0.0 & 0.0 & 0.0 & 0.0 & 0.0 & 1.1 & 0.0 & \textbf{0.2} \\
\bottomrule
\end{tabular}}
\end{table*}

\begin{table*}[ht]
\centering
\small
\caption{Differences in average progress rate and average success rate between each recovery strategy and the task-loss baseline for Qwen3-8B, with 95\% confidence intervals. $^{*}$ marks intervals that exclude zero.}
\label{tab:lace-final-ci}
{%
\begin{tabular}{@{}llcc@{}}
\toprule
\textbf{Model} & \textbf{Comparison} & \textbf{Progress rate} $\uparrow$ & \textbf{Success rate} $\uparrow$ \\
\midrule
SVD-70 & Longer recovery $-$ baseline & $+1.99^{*}$ {\scriptsize[$+0.41$, $+3.57$]} & $+0.48$ {\scriptsize[$+0.00$, $+1.19$]} \\
 & Logit distillation $-$ baseline & $-2.59^{*}$ {\scriptsize[$-3.69$, $-1.52$]} & $+0.00$ {\scriptsize[$+0.00$, $+0.00$]} \\
 & \lacepath{} $-$ baseline & $+21.68^{*}$ {\scriptsize[$+19.59$, $+23.73$]} & $+15.15^{*}$ {\scriptsize[$+13.10$, $+17.25$]} \\
\midrule
SVD-50 & Longer recovery $-$ baseline & $+2.32^{*}$ {\scriptsize[$+1.57$, $+3.09$]} & $+0.00$ {\scriptsize[$+0.00$, $+0.00$]} \\
 & Logit distillation $-$ baseline & $+1.35^{*}$ {\scriptsize[$+0.62$, $+2.14$]} & $+0.16$ {\scriptsize[$+0.00$, $+0.48$]} \\
 & \lacepath{} $-$ baseline & $+1.86^{*}$ {\scriptsize[$+0.97$, $+2.85$]} & $+0.24$ {\scriptsize[$+0.00$, $+0.71$]} \\
\midrule
FWSVD-70 & Longer recovery $-$ baseline & $-0.26$ {\scriptsize[$-2.26$, $+1.80$]} & $+0.64$ {\scriptsize[$-3.02$, $+4.23$]} \\
 & Logit distillation $-$ baseline & $-4.31^{*}$ {\scriptsize[$-6.53$, $-2.10$]} & $-2.55$ {\scriptsize[$-5.98$, $+0.78$]} \\
 & \lacepath{} $-$ baseline & $+3.00^{*}$ {\scriptsize[$+0.70$, $+5.32$]} & $+4.46^{*}$ {\scriptsize[$+0.83$, $+8.20$]} \\
\midrule
FWSVD-50 & Longer recovery $-$ baseline & $-1.44$ {\scriptsize[$-3.36$, $+0.39$]} & $+1.56^{*}$ {\scriptsize[$+0.09$, $+3.01$]} \\
 & Logit distillation $-$ baseline & $-2.41^{*}$ {\scriptsize[$-4.14$, $-0.67$]} & $-1.68^{*}$ {\scriptsize[$-2.97$, $-0.39$]} \\
 & \lacepath{} $-$ baseline & $+6.84^{*}$ {\scriptsize[$+4.49$, $+9.38$]} & $+6.84^{*}$ {\scriptsize[$+4.69$, $+9.25$]} \\
\midrule
BASEL-70 & Longer recovery $-$ baseline & $-3.37^{*}$ {\scriptsize[$-5.07$, $-1.63$]} & $-2.31$ {\scriptsize[$-4.62$, $+0.21$]} \\
 & Logit distillation $-$ baseline & $-1.71^{*}$ {\scriptsize[$-3.34$, $-0.08$]} & $+0.38$ {\scriptsize[$-2.37$, $+3.44$]} \\
 & \lacepath{} $-$ baseline & $+0.26$ {\scriptsize[$-1.72$, $+2.29$]} & $+4.53^{*}$ {\scriptsize[$+0.57$, $+8.45$]} \\
\midrule
BASEL-50 & Longer recovery $-$ baseline & $+1.34$ {\scriptsize[$-0.81$, $+3.43$]} & $-0.79$ {\scriptsize[$-3.09$, $+1.25$]} \\
 & Logit distillation $-$ baseline & $-0.12$ {\scriptsize[$-2.12$, $+1.79$]} & $-0.62$ {\scriptsize[$-2.89$, $+1.35$]} \\
 & \lacepath{} $-$ baseline & $+2.25^{*}$ {\scriptsize[$+0.13$, $+4.35$]} & $+2.06$ {\scriptsize[$-0.37$, $+4.30$]} \\
\bottomrule
\end{tabular}}
\end{table*}

\begin{table*}[ht]
\centering
\small
\caption{ Differences in average progress rate and average success rate between each recovery strategy and the task-loss baseline for Llama-3-8B-Instruct, with 95\% confidence intervals. $^{*}$ marks intervals that exclude zero.}
\label{tab:lace-final-ci-llama}
{%
\begin{tabular}{@{}llcc@{}}
\toprule
\textbf{Model} & \textbf{Comparison} & \textbf{Progress rate} $\uparrow$ & \textbf{Success rate} $\uparrow$ \\
\midrule
SVD-70 & Longer recovery $-$ baseline & $+1.35^{*}$ {\scriptsize[$+0.50$, $+2.25$]} & $+0.32$ {\scriptsize[$+0.00$, $+0.79$]} \\
 & Logit distillation $-$ baseline & $+1.23^{*}$ {\scriptsize[$+0.35$, $+2.12$]} & $-0.16$ {\scriptsize[$-0.48$, $+0.00$]} \\
 & \lacepath{} $-$ baseline & $+30.93^{*}$ {\scriptsize[$+28.80$, $+33.12$]} & $+21.00^{*}$ {\scriptsize[$+18.77$, $+23.47$]} \\
\midrule
SVD-50 & Longer recovery $-$ baseline & $+0.87^{*}$ {\scriptsize[$+0.36$, $+1.41$]} & $+0.00$ {\scriptsize[$+0.00$, $+0.00$]} \\
 & Logit distillation $-$ baseline & $+0.71^{*}$ {\scriptsize[$+0.18$, $+1.24$]} & $+0.00$ {\scriptsize[$+0.00$, $+0.00$]} \\
 & \lacepath{} $-$ baseline & $+2.55^{*}$ {\scriptsize[$+1.66$, $+3.42$]} & $+0.16$ {\scriptsize[$+0.00$, $+0.48$]} \\
\bottomrule
\end{tabular}}
\end{table*}

\subsection{Attention Alignment after Recovery}
\label{app:recovery-attention}

Figures~\ref{fig:lace-svd-inference} and~\ref{fig:lace-fwsvd-inference} compare attention under the inference-path setting before and after applying each AttnAlign variant (\lacepath{}, \laceqk{}, and \laceboth{}) to SVD-50 and FWSVD-50, respectively. 

\begin{figure*}[t]
    \centering

    \begin{subfigure}[t]{0.45\textwidth}
        \centering
        \includegraphics[width=\linewidth]{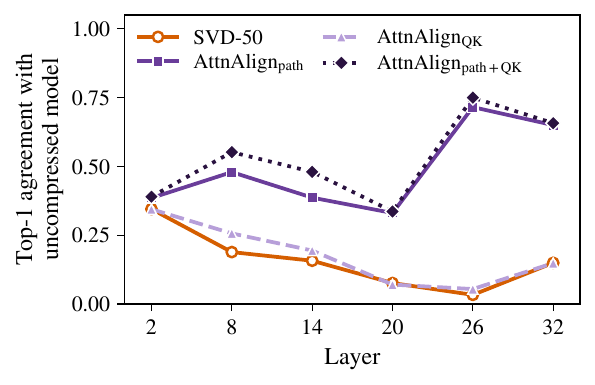}
        \caption{Top-1 agreement for SVD-50 and its AttnAlign variants.}
        \label{fig:lace-svd-top1}
    \end{subfigure}
    \hfill
    \begin{subfigure}[t]{0.45\textwidth}
        \centering
        \includegraphics[width=\linewidth]{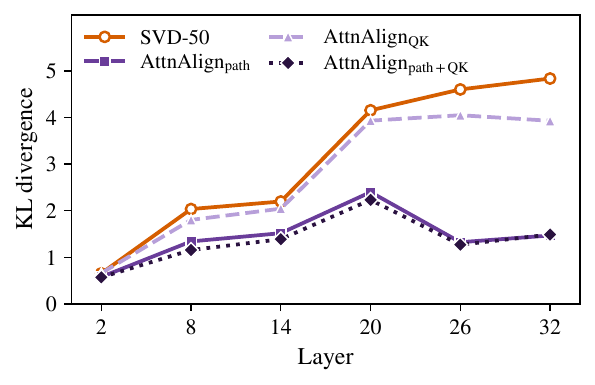}
        \caption{KL divergence for SVD-50 and its AttnAlign variants.}
        \label{fig:lace-svd-kl}
    \end{subfigure}

  \caption{
Attention-weight distribution differences between Qwen3-8B
and SVD-50 with and without each AttnAlign variant, with
each model using hidden states produced by its own forward
path (inference-path setting).
}
    \label{fig:lace-svd-inference}
\end{figure*}

\begin{figure*}[!ht]
    \centering

    \begin{subfigure}[t]{0.45\textwidth}
        \centering
        \includegraphics[width=\linewidth]{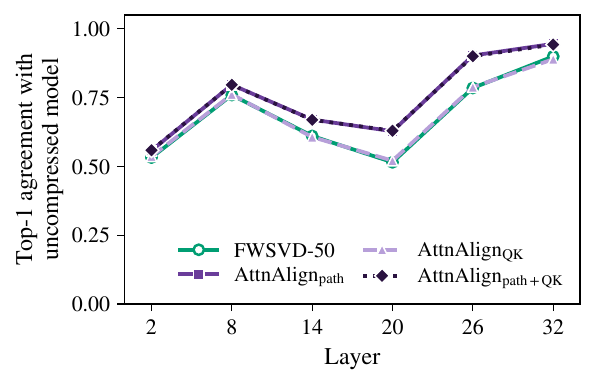}
        \caption{Top-1 agreement for FWSVD-50 and its AttnAlign variants.}
        \label{fig:lace-fwsvd-top1}
    \end{subfigure}
    \hfill
    \begin{subfigure}[t]{0.45\textwidth}
        \centering
        \includegraphics[width=\linewidth]{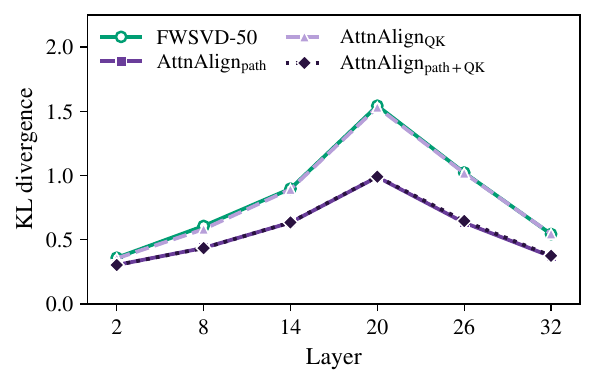}
        \caption{KL divergence for FWSVD-50 and its AttnAlign variants.}
        \label{fig:lace-fwsvd-kl}
    \end{subfigure}

   \caption{
Attention-weight distribution differences between Qwen3-8B
and FWSVD-50 with and without each AttnAlign variant, with
each model using hidden states produced by its own forward
path (inference-path setting).
}
    \label{fig:lace-fwsvd-inference}
\end{figure*}

\subsection{AttnAlign Variants
\label{app:ablation-qk}
}

Tables~\ref{tab:lace-agentboard} and~\ref{tab:lace-agentboard-llama} isolate the contribution of each attention objective for Qwen3-8B and Llama-3-8B-Instruct. Starting from the task-loss baseline, we add \(\mathcal{L}_{\mathrm{path}}\) only, \(\mathcal{L}_{\mathrm{QK}}\) only, or both (\lacepath{}, \laceqk{}, and \laceboth{}), and all other recovery settings are identical (Appendix~\ref{app:lace-reproducibility}). Tables~\ref{tab:lace-ablation-ci} and~\ref{tab:lace-ablation-ci-llama} report, for each of these three variants, the difference in average progress rate and success rate from task-loss recovery, with 95\% confidence intervals.

\begin{table*}[ht]
\caption{Progress rate and success rate (\%) of the three AttnAlign variants on AgentBoard for Qwen3-8B.}
\label{tab:lace-agentboard}
\centering
\resizebox{\textwidth}{!}{%
\begin{tabular}{llcccccccc}
\toprule
\textbf{Model} & \textbf{Metrics} & \textbf{AlfWorld} & \textbf{Jericho} & \textbf{PDDL} & \textbf{Tool-Query} & \textbf{Tool-Operation} & \textbf{ScienceWorld} & \textbf{WebShop} & \textbf{Avg} \\
\midrule
SVD-70 & Progress rate $\uparrow$ & 10.9 & 0.0 & 0.0 & 26.0 & 30.6 & 25.4 & 27.2 & 17.2 \\
 & Success rate $\uparrow$ & 0.0 & 0.0 & 0.0 & 0.0 & 0.0 & 0.0 & 0.0 & 0.0 \\
\addlinespace[2pt]
\rowcolor{gray!8}\lacepath{} & Progress rate $\uparrow$ & 71.5 & 0.0 & 3.3 & 40.7 & 43.8 & 43.6 & 68.9 & 38.8 \\
\rowcolor{gray!8} & Success rate $\uparrow$ & 56.7 & 0.0 & 1.7 & 10.0 & 0.0 & 13.3 & 24.3 & 15.1 \\
\addlinespace[2pt]
\rowcolor{gray!8}\laceqk{} & Progress rate $\uparrow$ & 12.3 & 1.4 & 0.0 & 24.9 & 36.0 & 3.7 & 26.9 & 15.0 \\
\rowcolor{gray!8} & Success rate $\uparrow$ & 0.0 & 0.0 & 0.0 & 0.0 & 0.0 & 0.0 & 0.0 & 0.0 \\
\addlinespace[2pt]
\rowcolor{gray!8}\laceboth{} & Progress rate $\uparrow$ & 83.5 & 0.0 & 3.1 & 45.3 & 54.2 & 43.2 & 70.0 & \textbf{42.7} \\
\rowcolor{gray!8} & Success rate $\uparrow$ & 73.1 & 0.0 & 1.7 & 13.3 & 5.0 & 11.1 & 27.5 & \textbf{18.8} \\
\midrule
SVD-50 & Progress rate $\uparrow$ & 9.2 & 0.0 & 0.0 & 8.3 & 27.0 & 1.6 & 7.6 & 7.7 \\
 & Success rate $\uparrow$ & 0.0 & 0.0 & 0.0 & 0.0 & 0.0 & 0.0 & 0.0 & 0.0 \\
\addlinespace[2pt]
\rowcolor{gray!8}\lacepath{} & Progress rate $\uparrow$ & 11.3 & 0.0 & 0.0 & 12.2 & 24.3 & 9.0 & 9.8 & \textbf{9.5} \\
\rowcolor{gray!8} & Success rate $\uparrow$ & 0.0 & 0.0 & 0.0 & 1.7 & 0.0 & 0.0 & 0.0 & \textbf{0.2} \\
\addlinespace[2pt]
\rowcolor{gray!8}\laceqk{} & Progress rate $\uparrow$ & 12.0 & 0.0 & 0.0 & 7.3 & 25.2 & 2.1 & 7.6 & 7.7 \\
\rowcolor{gray!8} & Success rate $\uparrow$ & 0.0 & 0.0 & 0.0 & 0.0 & 0.0 & 0.0 & 0.0 & 0.0 \\
\addlinespace[2pt]
\rowcolor{gray!8}\laceboth{} & Progress rate $\uparrow$ & 12.3 & 0.0 & 0.0 & 10.5 & 24.3 & 0.9 & 8.3 & 8.0 \\
\rowcolor{gray!8} & Success rate $\uparrow$ & 0.0 & 0.0 & 0.0 & 0.0 & 0.0 & 0.0 & 0.0 & 0.0 \\
\midrule
FWSVD-70 & Progress rate $\uparrow$ & 81.0 & 5.0 & 7.0 & 53.4 & 65.4 & 63.2 & 75.2 & 50.0 \\
 & Success rate $\uparrow$ & 76.1 & 0.0 & 1.7 & 23.3 & 25.0 & 43.3 & 37.5 & 29.6 \\
\addlinespace[2pt]
\rowcolor{gray!8}\lacepath{} & Progress rate $\uparrow$ & 86.4 & 4.2 & 11.2 & 51.9 & 73.2 & 68.9 & 75.3 & 53.0 \\
\rowcolor{gray!8} & Success rate $\uparrow$ & 82.8 & 0.0 & 3.3 & 23.3 & 40.0 & 50.0 & 38.6 & \textbf{34.0} \\
\addlinespace[2pt]
\rowcolor{gray!8}\laceqk{} & Progress rate $\uparrow$ & 76.6 & 4.4 & 7.2 & 53.7 & 71.3 & 66.9 & 75.0 & 50.7 \\
\rowcolor{gray!8} & Success rate $\uparrow$ & 70.9 & 0.0 & 1.7 & 23.3 & 35.0 & 45.6 & 38.6 & 30.7 \\
\addlinespace[2pt]
\rowcolor{gray!8}\laceboth{} & Progress rate $\uparrow$ & 85.5 & 5.3 & 12.5 & 53.9 & 74.9 & 64.2 & 75.3 & \textbf{53.1} \\
\rowcolor{gray!8} & Success rate $\uparrow$ & 80.6 & 0.0 & 3.3 & 23.3 & 45.0 & 46.7 & 39.0 & 34.0 \\
\midrule
FWSVD-50 & Progress rate $\uparrow$ & 79.8 & 0.0 & 0.0 & 28.9 & 36.8 & 6.2 & 55.1 & 29.6 \\
 & Success rate $\uparrow$ & 63.4 & 0.0 & 0.0 & 0.0 & 0.0 & 1.1 & 7.2 & 10.2 \\
\addlinespace[2pt]
\rowcolor{gray!8}\lacepath{} & Progress rate $\uparrow$ & 79.1 & 0.0 & 0.0 & 31.5 & 36.6 & 42.9 & 64.7 & \textbf{36.4} \\
\rowcolor{gray!8} & Success rate $\uparrow$ & 70.1 & 0.0 & 0.0 & 0.0 & 5.0 & 23.3 & 21.1 & \textbf{17.1} \\
\addlinespace[2pt]
\rowcolor{gray!8}\laceqk{} & Progress rate $\uparrow$ & 78.5 & 0.0 & 0.0 & 26.9 & 31.5 & 3.3 & 55.2 & 27.9 \\
\rowcolor{gray!8} & Success rate $\uparrow$ & 61.2 & 0.0 & 0.0 & 0.0 & 0.0 & 0.0 & 8.0 & 9.9 \\
\addlinespace[2pt]
\rowcolor{gray!8}\laceboth{} & Progress rate $\uparrow$ & 73.3 & 0.0 & 0.0 & 30.3 & 30.7 & 37.4 & 63.5 & 33.6 \\
\rowcolor{gray!8} & Success rate $\uparrow$ & 63.4 & 0.0 & 0.0 & 1.7 & 0.0 & 18.9 & 21.1 & 15.0 \\
\midrule
BASEL-70 & Progress rate $\uparrow$ & 88.1 & 0.0 & 6.3 & 53.2 & 68.9 & 67.4 & 74.2 & 51.1 \\
 & Success rate $\uparrow$ & 82.1 & 0.0 & 1.7 & 20.0 & 20.0 & 44.4 & 31.9 & 28.6 \\
\addlinespace[2pt]
\rowcolor{gray!8}\lacepath{} & Progress rate $\uparrow$ & 82.6 & 1.2 & 0.3 & 48.3 & 76.2 & 78.6 & 72.7 & \textbf{51.4} \\
\rowcolor{gray!8} & Success rate $\uparrow$ & 75.4 & 0.0 & 0.0 & 18.3 & 45.0 & 60.0 & 33.1 & \textbf{33.1} \\
\addlinespace[2pt]
\rowcolor{gray!8}\laceqk{} & Progress rate $\uparrow$ & 91.7 & 0.0 & 3.6 & 49.5 & 71.5 & 51.6 & 73.9 & 48.8 \\
\rowcolor{gray!8} & Success rate $\uparrow$ & 84.3 & 0.0 & 1.7 & 18.3 & 35.0 & 32.2 & 34.7 & 29.5 \\
\addlinespace[2pt]
\rowcolor{gray!8}\laceboth{} & Progress rate $\uparrow$ & 84.8 & 0.0 & 0.3 & 49.3 & 67.4 & 80.7 & 72.8 & 50.8 \\
\rowcolor{gray!8} & Success rate $\uparrow$ & 76.9 & 0.0 & 0.0 & 21.7 & 40.0 & 58.9 & 33.1 & 32.9 \\
\midrule
BASEL-50 & Progress rate $\uparrow$ & 65.3 & 0.0 & 0.0 & 33.7 & 38.6 & 34.7 & 54.7 & 32.4 \\
 & Success rate $\uparrow$ & 54.5 & 0.0 & 0.0 & 8.3 & 5.0 & 11.1 & 10.4 & 12.8 \\
\addlinespace[2pt]
\rowcolor{gray!8}\lacepath{} & Progress rate $\uparrow$ & 69.6 & 0.0 & 0.0 & 23.3 & 31.2 & 56.3 & 62.3 & \textbf{34.7} \\
\rowcolor{gray!8} & Success rate $\uparrow$ & 57.5 & 0.0 & 0.0 & 5.0 & 0.0 & 23.3 & 17.9 & \textbf{14.8} \\
\addlinespace[2pt]
\rowcolor{gray!8}\laceqk{} & Progress rate $\uparrow$ & 68.7 & 0.0 & 0.0 & 32.0 & 46.1 & 33.0 & 58.0 & 34.0 \\
\rowcolor{gray!8} & Success rate $\uparrow$ & 57.5 & 0.0 & 0.0 & 6.7 & 5.0 & 8.9 & 11.2 & 12.7 \\
\addlinespace[2pt]
\rowcolor{gray!8}\laceboth{} & Progress rate $\uparrow$ & 73.5 & 0.0 & 0.0 & 25.9 & 27.1 & 48.6 & 62.8 & 34.0 \\
\rowcolor{gray!8} & Success rate $\uparrow$ & 62.7 & 0.0 & 0.0 & 3.3 & 0.0 & 20.0 & 16.3 & 14.6 \\
\bottomrule
\end{tabular}}
\end{table*}

\begin{table*}[ht]
\caption{Progress rate and success rate (\%) of the three AttnAlign variants on AgentBoard for Llama-3-8B-Instruct.}
\label{tab:lace-agentboard-llama}
\centering
\resizebox{\textwidth}{!}{%
\begin{tabular}{llcccccccc}
\toprule
\textbf{Model} & \textbf{Metrics} & \textbf{AlfWorld} & \textbf{Jericho} & \textbf{PDDL} & \textbf{Tool-Query} & \textbf{Tool-Operation} & \textbf{ScienceWorld} & \textbf{WebShop} & \textbf{Avg} \\
\midrule
SVD-70 & Progress rate $\uparrow$ & 15.1 & 0.0 & 0.0 & 7.8 & 25.2 & 22.4 & 3.3 & 10.5 \\
 & Success rate $\uparrow$ & 0.0 & 0.0 & 0.0 & 0.0 & 0.0 & 1.1 & 0.0 & 0.2 \\
\addlinespace[2pt]
\rowcolor{gray!8}\lacepath{} & Progress rate $\uparrow$ & 91.4 & 0.0 & 0.0 & 31.8 & 43.8 & 62.3 & 61.0 & \textbf{41.5} \\
\rowcolor{gray!8} & Success rate $\uparrow$ & 89.6 & 0.0 & 0.0 & 8.3 & 5.0 & 28.9 & 16.3 & \textbf{21.2} \\
\addlinespace[2pt]
\rowcolor{gray!8}\laceqk{} & Progress rate $\uparrow$ & 15.5 & 0.0 & 0.0 & 11.4 & 26.3 & 18.9 & 3.1 & 10.8 \\
\rowcolor{gray!8} & Success rate $\uparrow$ & 0.7 & 0.0 & 0.0 & 0.0 & 0.0 & 0.0 & 0.0 & 0.1 \\
\addlinespace[2pt]
\rowcolor{gray!8}\laceboth{} & Progress rate $\uparrow$ & 93.3 & 0.0 & 0.0 & 34.1 & 39.4 & 59.4 & 60.8 & 41.0 \\
\rowcolor{gray!8} & Success rate $\uparrow$ & 89.6 & 0.0 & 0.0 & 5.0 & 5.0 & 28.9 & 16.3 & 20.7 \\
\midrule
SVD-50 & Progress rate $\uparrow$ & 8.0 & 0.0 & 0.0 & 9.3 & 28.0 & 2.7 & 1.2 & 7.0 \\
 & Success rate $\uparrow$ & 0.0 & 0.0 & 0.0 & 0.0 & 0.0 & 0.0 & 0.0 & 0.0 \\
\addlinespace[2pt]
\rowcolor{gray!8}\lacepath{} & Progress rate $\uparrow$ & 14.2 & 0.0 & 0.0 & 10.7 & 24.3 & 15.0 & 2.8 & 9.6 \\
\rowcolor{gray!8} & Success rate $\uparrow$ & 0.0 & 0.0 & 0.0 & 0.0 & 0.0 & 1.1 & 0.0 & 0.2 \\
\addlinespace[2pt]
\rowcolor{gray!8}\laceqk{} & Progress rate $\uparrow$ & 10.8 & 0.0 & 0.0 & 10.4 & 27.0 & 4.5 & 0.6 & 7.6 \\
\rowcolor{gray!8} & Success rate $\uparrow$ & 0.0 & 0.0 & 0.0 & 0.0 & 0.0 & 0.0 & 0.0 & 0.0 \\
\addlinespace[2pt]
\rowcolor{gray!8}\laceboth{} & Progress rate $\uparrow$ & 16.1 & 0.7 & 0.0 & 11.3 & 24.3 & 13.8 & 9.4 & \textbf{10.8} \\
\rowcolor{gray!8} & Success rate $\uparrow$ & 2.2 & 0.0 & 0.0 & 0.0 & 0.0 & 1.1 & 0.0 & \textbf{0.5} \\
\bottomrule
\end{tabular}}
\end{table*}

\begin{table*}[ht]
\centering
\small
\caption{Differences in average progress rate and average success rate between each AttnAlign variant and the task-loss baseline for Qwen3-8B.}
\label{tab:lace-ablation-ci}
{%
\begin{tabular}{@{}llcc@{}}
\toprule
\textbf{Baseline} & \textbf{Comparison} & \textbf{Progress rate} $\uparrow$ & \textbf{Success rate} $\uparrow$ \\
\midrule
SVD-70 & \lacepath{} $-$ baseline & $+21.68^{*}$ {\scriptsize[$+19.59$, $+23.73$]} & $+15.15^{*}$ {\scriptsize[$+13.10$, $+17.25$]} \\
 & \laceqk{} $-$ baseline & $-2.14^{*}$ {\scriptsize[$-3.25$, $-0.95$]} & $+0.00$ {\scriptsize[$+0.00$, $+0.00$]} \\
\rowcolor{gray!15} & \laceboth{} $-$ baseline & $+25.59^{*}$ {\scriptsize[$+23.63$, $+27.62$]} & $+18.82^{*}$ {\scriptsize[$+16.44$, $+21.45$]} \\
\midrule
SVD-50 & \lacepath{} $-$ baseline & $+1.86^{*}$ {\scriptsize[$+0.97$, $+2.85$]} & $+0.24$ {\scriptsize[$+0.00$, $+0.71$]} \\
 & \laceqk{} $-$ baseline & $+0.07$ {\scriptsize[$-0.72$, $+0.84$]} & $+0.00$ {\scriptsize[$+0.00$, $+0.00$]} \\
\rowcolor{gray!15} & \laceboth{} $-$ baseline & $+0.36$ {\scriptsize[$-0.41$, $+1.11$]} & $+0.00$ {\scriptsize[$+0.00$, $+0.00$]} \\
\midrule
FWSVD-70 & \lacepath{} $-$ baseline & $+3.00^{*}$ {\scriptsize[$+0.70$, $+5.32$]} & $+4.46^{*}$ {\scriptsize[$+0.83$, $+8.20$]} \\
 & \laceqk{} $-$ baseline & $+0.73$ {\scriptsize[$-1.64$, $+3.09$]} & $+1.17$ {\scriptsize[$-2.81$, $+5.13$]} \\
\rowcolor{gray!15} & \laceboth{} $-$ baseline & $+3.06^{*}$ {\scriptsize[$+1.02$, $+5.17$]} & $+4.44^{*}$ {\scriptsize[$+1.53$, $+7.70$]} \\
\midrule
FWSVD-50 & \lacepath{} $-$ baseline & $+6.84^{*}$ {\scriptsize[$+4.49$, $+9.38$]} & $+6.84^{*}$ {\scriptsize[$+4.69$, $+9.25$]} \\
 & \laceqk{} $-$ baseline & $-1.64$ {\scriptsize[$-3.35$, $+0.04$]} & $-0.36$ {\scriptsize[$-1.38$, $+0.64$]} \\
\rowcolor{gray!15} & \laceboth{} $-$ baseline & $+4.04^{*}$ {\scriptsize[$+1.80$, $+6.34$]} & $+4.77^{*}$ {\scriptsize[$+2.83$, $+6.75$]} \\
\midrule
BASEL-70 & \lacepath{} $-$ baseline & $+0.26$ {\scriptsize[$-1.72$, $+2.29$]} & $+4.53^{*}$ {\scriptsize[$+0.57$, $+8.45$]} \\
 & \laceqk{} $-$ baseline & $-2.32^{*}$ {\scriptsize[$-4.19$, $-0.48$]} & $+0.88$ {\scriptsize[$-2.62$, $+4.53$]} \\
\rowcolor{gray!15} & \laceboth{} $-$ baseline & $-0.39$ {\scriptsize[$-2.77$, $+2.03$]} & $+4.35^{*}$ {\scriptsize[$+0.05$, $+8.74$]} \\
\midrule
BASEL-50 & \lacepath{} $-$ baseline & $+2.25^{*}$ {\scriptsize[$+0.13$, $+4.35$]} & $+2.06$ {\scriptsize[$-0.37$, $+4.30$]} \\
 & \laceqk{} $-$ baseline & $+1.54$ {\scriptsize[$-0.66$, $+3.72$]} & $-0.02$ {\scriptsize[$-2.67$, $+2.62$]} \\
\rowcolor{gray!15} & \laceboth{} $-$ baseline & $+1.56$ {\scriptsize[$-0.59$, $+3.74$]} & $+1.87$ {\scriptsize[$-0.59$, $+4.09$]} \\
\bottomrule
\end{tabular}}
\end{table*}

\begin{table*}[ht]
\centering
\small
\caption{Differences in average progress rate and average success rate between each AttnAlign variant and the task-loss baseline for Llama-3-8B-Instruct.
}
\label{tab:lace-ablation-ci-llama}
{%
\begin{tabular}{@{}llcc@{}}
\toprule
\textbf{Baseline} & \textbf{Comparison} & \textbf{Progress rate} $\uparrow$ & \textbf{Success rate} $\uparrow$ \\
\midrule
SVD-70 & \lacepath{} $-$ baseline & $+30.93^{*}$ {\scriptsize[$+28.80$, $+33.12$]} & $+21.00^{*}$ {\scriptsize[$+18.77$, $+23.47$]} \\
 & \laceqk{} $-$ baseline & $+0.23$ {\scriptsize[$-0.86$, $+1.30$]} & $-0.05$ {\scriptsize[$-0.48$, $+0.32$]} \\
 & \laceboth{} $-$ baseline & $+30.46^{*}$ {\scriptsize[$+28.44$, $+32.52$]} & $+20.52^{*}$ {\scriptsize[$+18.36$, $+22.94$]} \\
\midrule
SVD-50 & \lacepath{} $-$ baseline & $+2.55^{*}$ {\scriptsize[$+1.66$, $+3.42$]} & $+0.16$ {\scriptsize[$+0.00$, $+0.48$]} \\
 & \laceqk{} $-$ baseline & $+0.59^{*}$ {\scriptsize[$+0.08$, $+1.07$]} & $+0.00$ {\scriptsize[$+0.00$, $+0.00$]} \\
 & \laceboth{} $-$ baseline & $+3.77^{*}$ {\scriptsize[$+2.79$, $+4.75$]} & $+0.48^{*}$ {\scriptsize[$+0.11$, $+1.01$]} \\
\bottomrule
\end{tabular}}
\end{table*}

\subsection{Gradients into Preceding Layers}
\label{app:path-sg}

In \lacepath{}, the gradient of \(\mathcal{L}_{\mathrm{path}}\) is used to update both the Q/K projection weights of the current layer and the weights of the preceding compressed layers (Section~\ref{sec:lace-recovery-method}).
To test which of these updates improves agent performance, we prevent the gradient of \(\mathcal{L}_{\mathrm{path}}\) from flowing into the preceding compressed layers.
We compute the attention-weight distribution of the compressed model from the detached compressed hidden state, \(\widetilde{\boldsymbol{\alpha}}^{(l)} = A^{(l)}\!\left( \mathrm{sg}(\mathbf{x}_{\mathrm{cmp}}^{(l)}); \widetilde{\mathbf{W}}_Q^{(l)},\widetilde{\mathbf{W}}_K^{(l)} \right)\), and keep \(\boldsymbol{\alpha}_{\mathrm{ref}}^{(l)}\) and \(\mathcal{L}_{\mathrm{path}}\) unchanged.
With this change, \(\mathcal{L}_{\mathrm{path}}\) updates only the Q/K projection weights of the current layer.
We call this setting \lacepath{} (stop-gradient).
\lacepath{} (stop-gradient) differs from \lacepath{} only in whether the gradient of \(\mathcal{L}_{\mathrm{path}}\) flows into the preceding compressed layers.
All other recovery settings are the same as for \lacepath{} (Appendix~\ref{app:lace-reproducibility}).

Table~\ref{tab:lace-path-sg} compares \lacepath{} (stop-gradient) with task-loss recovery and \lacepath{} on Qwen3-8B.
When the gradient of \(\mathcal{L}_{\mathrm{path}}\) is stopped from flowing into the preceding compressed layers, \lacepath{} performs no better than task-loss recovery.
For SVD-70, the average progress rate is 38.8\% with \lacepath{} and 16.4\% with \lacepath{} (stop-gradient), which is close to the 17.2\% of task-loss recovery.
For FWSVD-70, the average progress rate decreases from 53.0\% with \lacepath{} to 50.1\% with \lacepath{} (stop-gradient).
Thus, the improvement of AttnAlign$_{\mathrm{path}}$ depends on allowing gradients from $\mathcal{L}_{\mathrm{path}}$ to update the preceding compressed layers (Section~\ref{sec:lace-from-behavioral-to-shift}).

\begin{table*}[ht]
\caption{Progress rate and success rate (\%) of task-loss recovery, \lacepath{}, and \lacepath{} (stop-gradient) on AgentBoard for Qwen3-8B.}
\label{tab:lace-path-sg}
\centering
\resizebox{\textwidth}{!}{%
\begin{tabular}{llcccccccc}
\toprule
\textbf{Model} & \textbf{Metrics} & \textbf{AlfWorld} & \textbf{Jericho} & \textbf{PDDL} & \textbf{Tool-Query} & \textbf{Tool-Operation} & \textbf{ScienceWorld} & \textbf{WebShop} & \textbf{Avg} \\
\midrule
SVD-70 & Progress rate $\uparrow$ & 10.9 & 0.0 & 0.0 & 26.0 & 30.6 & 25.4 & 27.2 & 17.2 \\
 & Success rate $\uparrow$ & 0.0 & 0.0 & 0.0 & 0.0 & 0.0 & 0.0 & 0.0 & 0.0 \\
\addlinespace[2pt]
\rowcolor{gray!8}\lacepath{} & Progress rate $\uparrow$ & 71.5 & 0.0 & 3.3 & 40.7 & 43.8 & 43.6 & 68.9 & \textbf{38.8} \\
\rowcolor{gray!8} & Success rate $\uparrow$ & 56.7 & 0.0 & 1.7 & 10.0 & 0.0 & 13.3 & 24.3 & \textbf{15.1} \\
\addlinespace[2pt]
\rowcolor{gray!8}\lacepath{} (stop-gradient) & Progress rate $\uparrow$ & 10.8 & 0.0 & 0.8 & 26.2 & 32.8 & 18.9 & 25.5 & 16.4 \\
\rowcolor{gray!8} & Success rate $\uparrow$ & 0.0 & 0.0 & 0.0 & 1.7 & 0.0 & 0.0 & 0.0 & 0.2 \\
\midrule
SVD-50 & Progress rate $\uparrow$ & 9.2 & 0.0 & 0.0 & 8.3 & 27.0 & 1.6 & 7.6 & 7.7 \\
 & Success rate $\uparrow$ & 0.0 & 0.0 & 0.0 & 0.0 & 0.0 & 0.0 & 0.0 & 0.0 \\
\addlinespace[2pt]
\rowcolor{gray!8}\lacepath{} & Progress rate $\uparrow$ & 11.3 & 0.0 & 0.0 & 12.2 & 24.3 & 9.0 & 9.8 & \textbf{9.5} \\
\rowcolor{gray!8} & Success rate $\uparrow$ & 0.0 & 0.0 & 0.0 & 1.7 & 0.0 & 0.0 & 0.0 & \textbf{0.2} \\
\addlinespace[2pt]
\rowcolor{gray!8}\lacepath{} (stop-gradient) & Progress rate $\uparrow$ & 12.6 & 0.0 & 0.0 & 7.3 & 27.0 & 0.0 & 9.5 & 8.1 \\
\rowcolor{gray!8} & Success rate $\uparrow$ & 0.0 & 0.0 & 0.0 & 0.0 & 0.0 & 0.0 & 0.0 & 0.0 \\
\midrule
FWSVD-70 & Progress rate $\uparrow$ & 81.0 & 5.0 & 7.0 & 53.4 & 65.4 & 63.2 & 75.2 & 50.0 \\
 & Success rate $\uparrow$ & 76.1 & 0.0 & 1.7 & 23.3 & 25.0 & 43.3 & 37.5 & 29.6 \\
\addlinespace[2pt]
\rowcolor{gray!8}\lacepath{} & Progress rate $\uparrow$ & 86.4 & 4.2 & 11.2 & 51.9 & 73.2 & 68.9 & 75.3 & \textbf{53.0} \\
\rowcolor{gray!8} & Success rate $\uparrow$ & 82.8 & 0.0 & 3.3 & 23.3 & 40.0 & 50.0 & 38.6 & \textbf{34.0} \\
\addlinespace[2pt]
\rowcolor{gray!8}\lacepath{} (stop-gradient) & Progress rate $\uparrow$ & 82.0 & 4.2 & 5.7 & 55.2 & 73.0 & 56.4 & 74.6 & 50.1 \\
\rowcolor{gray!8} & Success rate $\uparrow$ & 77.6 & 0.0 & 1.7 & 23.3 & 40.0 & 38.9 & 37.8 & 31.3 \\
\midrule
FWSVD-50 & Progress rate $\uparrow$ & 79.8 & 0.0 & 0.0 & 28.9 & 36.8 & 6.2 & 55.1 & 29.6 \\
 & Success rate $\uparrow$ & 63.4 & 0.0 & 0.0 & 0.0 & 0.0 & 1.1 & 7.2 & 10.2 \\
\addlinespace[2pt]
\rowcolor{gray!8}\lacepath{} & Progress rate $\uparrow$ & 79.1 & 0.0 & 0.0 & 31.5 & 36.6 & 42.9 & 64.7 & \textbf{36.4} \\
\rowcolor{gray!8} & Success rate $\uparrow$ & 70.1 & 0.0 & 0.0 & 0.0 & 5.0 & 23.3 & 21.1 & \textbf{17.1} \\
\addlinespace[2pt]
\rowcolor{gray!8}\lacepath{} (stop-gradient) & Progress rate $\uparrow$ & 74.8 & 0.0 & 0.3 & 25.4 & 30.4 & 3.4 & 49.4 & 26.2 \\
\rowcolor{gray!8} & Success rate $\uparrow$ & 55.2 & 0.0 & 0.0 & 0.0 & 0.0 & 0.0 & 7.2 & 8.9 \\
\midrule
BASEL-70 & Progress rate $\uparrow$ & 88.1 & 0.0 & 6.3 & 53.2 & 68.9 & 67.4 & 74.2 & 51.1 \\
 & Success rate $\uparrow$ & 82.1 & 0.0 & 1.7 & 20.0 & 20.0 & 44.4 & 31.9 & 28.6 \\
\addlinespace[2pt]
\rowcolor{gray!8}\lacepath{} & Progress rate $\uparrow$ & 82.6 & 1.2 & 0.3 & 48.3 & 76.2 & 78.6 & 72.7 & \textbf{51.4} \\
\rowcolor{gray!8} & Success rate $\uparrow$ & 75.4 & 0.0 & 0.0 & 18.3 & 45.0 & 60.0 & 33.1 & \textbf{33.1} \\
\addlinespace[2pt]
\rowcolor{gray!8}\lacepath{} (stop-gradient) & Progress rate $\uparrow$ & 87.6 & 0.0 & 7.9 & 50.5 & 68.8 & 57.8 & 72.7 & 49.3 \\
\rowcolor{gray!8} & Success rate $\uparrow$ & 82.8 & 0.0 & 3.3 & 21.7 & 25.0 & 34.4 & 32.7 & 28.6 \\
\midrule
BASEL-50 & Progress rate $\uparrow$ & 65.3 & 0.0 & 0.0 & 33.7 & 38.6 & 34.7 & 54.7 & 32.4 \\
 & Success rate $\uparrow$ & 54.5 & 0.0 & 0.0 & 8.3 & 5.0 & 11.1 & 10.4 & 12.8 \\
\addlinespace[2pt]
\rowcolor{gray!8}\lacepath{} & Progress rate $\uparrow$ & 69.6 & 0.0 & 0.0 & 23.3 & 31.2 & 56.3 & 62.3 & \textbf{34.7} \\
\rowcolor{gray!8} & Success rate $\uparrow$ & 57.5 & 0.0 & 0.0 & 5.0 & 0.0 & 23.3 & 17.9 & \textbf{14.8} \\
\addlinespace[2pt]
\rowcolor{gray!8}\lacepath{} (stop-gradient) & Progress rate $\uparrow$ & 58.7 & 0.0 & 0.0 & 27.1 & 32.5 & 31.5 & 57.0 & 29.5 \\
\rowcolor{gray!8} & Success rate $\uparrow$ & 42.5 & 0.0 & 0.0 & 1.7 & 0.0 & 7.8 & 12.4 & 9.2 \\
\bottomrule
\end{tabular}}
\end{table*}

\subsection{Variability Across Seeds}
\label{app:seeds}

We repeat task-loss recovery and \lacepath{} with three random seeds (42, 43, and 44) for SVD-70, FWSVD-70, and BASEL-70 on Qwen3-8B, and compare \lacepath{} with task-loss recovery across the three seeds.
Table~\ref{tab:lace-seeds} reports the mean and the standard deviation over the three seeds.

For all three compression methods and all three seeds, \lacepath{} reaches a higher average progress rate and a higher average success rate than task-loss recovery.
For SVD-70, the average progress rate increases from 17.9 $\pm$ 1.9\% to 38.5 $\pm$ 1.6\% and the average success rate from 0.0 $\pm$ 0.0\% to 15.5 $\pm$ 1.1\%.
For FWSVD-70, the average progress rate increases from 49.8 $\pm$ 1.4\% to 52.5 $\pm$ 0.8\% and the average success rate from 29.8 $\pm$ 0.8\% to 33.3 $\pm$ 1.5\%.
For BASEL-70, the average progress rate increases from 49.7 $\pm$ 1.5\% to 50.9 $\pm$ 0.7\% and the average success rate from 27.5 $\pm$ 1.4\% to 32.0 $\pm$ 1.1\%.
These average gains are close to those of the results in Table~\ref{tab:lace-final-qwen}.

\begin{table*}[ht]
\caption{Progress rate and success rate (\%) of task-loss recovery and \lacepath{} on AgentBoard for Qwen3-8B, reported as mean $\pm$ standard deviation over three random seeds (42, 43, and 44).}
\label{tab:lace-seeds}
\centering
\resizebox{\textwidth}{!}{%
\begin{tabular}{llcccccccc}
\toprule
\textbf{Model} & \textbf{Metrics} & \textbf{AlfWorld} & \textbf{Jericho} & \textbf{PDDL} & \textbf{Tool-Query} & \textbf{Tool-Operation} & \textbf{ScienceWorld} & \textbf{WebShop} & \textbf{Avg} \\
\midrule
SVD-70 & Progress rate $\uparrow$ & 12.3 $\pm$ 2.0 & 0.0 $\pm$ 0.0 & 0.0 $\pm$ 0.0 & 26.2 $\pm$ 0.6 & 38.7 $\pm$ 7.4 & 15.5 $\pm$ 9.5 & 32.6 $\pm$ 9.7 & 17.9 $\pm$ 1.9 \\
 & Success rate $\uparrow$ & 0.0 $\pm$ 0.0 & 0.0 $\pm$ 0.0 & 0.0 $\pm$ 0.0 & 0.0 $\pm$ 0.0 & 0.0 $\pm$ 0.0 & 0.0 $\pm$ 0.0 & 0.0 $\pm$ 0.0 & 0.0 $\pm$ 0.0 \\
\addlinespace[2pt]
\rowcolor{gray!8}\lacepath{} & Progress rate $\uparrow$ & 72.1 $\pm$ 1.1 & 0.0 $\pm$ 0.0 & 1.4 $\pm$ 1.7 & 41.1 $\pm$ 1.8 & 45.2 $\pm$ 5.1 & 43.4 $\pm$ 5.7 & 66.0 $\pm$ 2.6 & \textbf{38.5} $\pm$ 1.6 \\
\rowcolor{gray!8} & Success rate $\uparrow$ & 58.5 $\pm$ 3.0 & 0.0 $\pm$ 0.0 & 0.6 $\pm$ 1.0 & 11.7 $\pm$ 1.7 & 0.0 $\pm$ 0.0 & 14.4 $\pm$ 4.0 & 23.2 $\pm$ 1.0 & \textbf{15.5} $\pm$ 1.1 \\
\midrule
FWSVD-70 & Progress rate $\uparrow$ & 79.7 $\pm$ 1.6 & 5.3 $\pm$ 0.8 & 5.2 $\pm$ 1.8 & 53.0 $\pm$ 1.2 & 66.1 $\pm$ 2.0 & 64.1 $\pm$ 7.2 & 75.3 $\pm$ 0.4 & 49.8 $\pm$ 1.4 \\
 & Success rate $\uparrow$ & 73.4 $\pm$ 2.4 & 0.0 $\pm$ 0.0 & 1.1 $\pm$ 1.0 & 21.1 $\pm$ 2.5 & 30.0 $\pm$ 5.0 & 44.4 $\pm$ 6.2 & 38.2 $\pm$ 1.1 & 29.8 $\pm$ 0.8 \\
\addlinespace[2pt]
\rowcolor{gray!8}\lacepath{} & Progress rate $\uparrow$ & 86.5 $\pm$ 1.4 & 5.1 $\pm$ 1.2 & 11.8 $\pm$ 1.7 & 51.8 $\pm$ 0.5 & 70.1 $\pm$ 3.1 & 66.7 $\pm$ 3.0 & 75.2 $\pm$ 0.5 & \textbf{52.5} $\pm$ 0.8 \\
\rowcolor{gray!8} & Success rate $\uparrow$ & 82.3 $\pm$ 1.6 & 0.0 $\pm$ 0.0 & 5.0 $\pm$ 1.7 & 21.1 $\pm$ 2.5 & 36.7 $\pm$ 5.8 & 49.3 $\pm$ 1.3 & 38.4 $\pm$ 1.6 & \textbf{33.3} $\pm$ 1.5 \\
\midrule
BASEL-70 & Progress rate $\uparrow$ & 83.5 $\pm$ 4.9 & 0.0 $\pm$ 0.0 & 3.9 $\pm$ 2.8 & 51.9 $\pm$ 1.6 & 66.5 $\pm$ 3.7 & 68.0 $\pm$ 1.7 & 73.8 $\pm$ 0.5 & 49.7 $\pm$ 1.5 \\
 & Success rate $\uparrow$ & 76.9 $\pm$ 7.2 & 0.0 $\pm$ 0.0 & 1.1 $\pm$ 1.0 & 18.3 $\pm$ 1.7 & 20.0 $\pm$ 5.0 & 43.3 $\pm$ 4.0 & 32.5 $\pm$ 0.8 & 27.5 $\pm$ 1.4 \\
\addlinespace[2pt]
\rowcolor{gray!8}\lacepath{} & Progress rate $\uparrow$ & 83.8 $\pm$ 2.8 & 0.8 $\pm$ 0.7 & 0.4 $\pm$ 0.2 & 50.7 $\pm$ 2.4 & 73.2 $\pm$ 3.7 & 74.5 $\pm$ 4.4 & 72.7 $\pm$ 0.7 & \textbf{50.9} $\pm$ 0.7 \\
\rowcolor{gray!8} & Success rate $\uparrow$ & 76.6 $\pm$ 1.6 & 0.0 $\pm$ 0.0 & 0.0 $\pm$ 0.0 & 20.6 $\pm$ 1.9 & 40.0 $\pm$ 8.7 & 52.2 $\pm$ 7.8 & 34.4 $\pm$ 1.7 & \textbf{32.0} $\pm$ 1.1 \\
\bottomrule
\end{tabular}}
\end{table*}

\subsection{Recovery Cost}
\label{app:recovery-cost}

We measure the recovery-time overhead of \laceboth{} using the same settings and hardware as standard task-loss recovery. For SVD-50, the full recovery, including model loading, takes \(5.36\) GPU-hours for standard recovery and \(6.59\) GPU-hours for \laceboth{}, a factor of \(1.23\).
Table~\ref{tab:recovery-cost} reports the time per optimizer step of standard recovery and \laceboth{} for compressed models. \laceboth{} requires between \(1.19\times\) and \(1.29\times\) the time per optimizer step of standard recovery. This overhead is a one-time training cost and does not apply at inference.
The additional computation comes mainly from the
forward pass through the frozen reference model.
AttnAlign adds no parameters, does not modify the architecture of the compressed model, and introduces no additional inference-time operations. Thus, AttnAlign preserves the model size and per-forward-pass computational structure of the underlying low-rank compressed model. Since the inference efficiency of these low-rank factorization methods has already been investigated in prior work~\citep{fwswd,basel}, we focus on evaluating the impact of low-rank factorization on agentic capabilities and recovering the resulting performance degradation, rather than re-evaluating inference efficiency.

\begin{table}[!ht]
\centering
\scriptsize
\caption{Training time per optimizer step for Qwen3-8B compressed models.}
\label{tab:recovery-cost}
\begin{tabular}{lccc}
\toprule
\textbf{Model} & \textbf{Standard recovery (s/step)} & \textbf{\laceboth{} (s/step)} & \textbf{Ratio} \\
\midrule
SVD-70   & 6.52 & 7.82 & 1.20$\times$ \\
SVD-50   & 4.71 & 6.01 & 1.28$\times$ \\
FWSVD-70 & 6.20 & 7.50 & 1.21$\times$ \\
FWSVD-50 & 4.43 & 5.73 & 1.29$\times$ \\
BASEL-70 & 6.80 & 8.10 & 1.19$\times$ \\
BASEL-50 & 4.88 & 6.18 & 1.27$\times$ \\
\bottomrule
\end{tabular}
\end{table}

\section{Training and Evaluation Details}
\label{app:train_evaluation_protocol}
Appendix ~\ref{app:lace-reproducibility} details the compression procedure and the recovery settings shared by the AgentBoard baselines, AttnAlign variants, and other recovery strategies. Appendix~\ref{app:evaluation-settings} describes the evaluation setup for each benchmark, including decoding, generation budgets, judges, and test-set sizes. Appendix~\ref{app:confidence-intervals} explains how the confidence intervals for the differences between recovery strategies and task-loss recovery are computed.

\subsection{Implementation Details and Reproducibility
\label{app:lace-reproducibility}
}

\paragraph{Compression.}
SVD, FWSVD, and BASEL factorize every linear layer in the attention and MLP blocks, namely the query, key, value, and output projections and the gate, up, and down projections. The embedding layer, the normalization layers, and the output layer are not compressed. The rank is chosen separately for each matrix. For SVD, each matrix keeps the largest number of leading singular values for which the ratio of the sum of the retained singular values to the sum of all singular values is at most \(k\%\). FWSVD applies the same rule to the Fisher-weighted matrix~\citep{fwswd}, with the Fisher information estimated from one pass over the capability-specific compression data listed in Table~\ref{tab:lacebench_overview}. BASEL selects the bases of each matrix using the magnitudes of their singular values relearned on the capability-specific compression data listed in Table~\ref{tab:lacebench_overview}~\citep{basel}.\footnote{\url{https://github.com/Iowa-State-University-AI-System-Group/Basel}}

\paragraph{Recovery Strategies.}

Table~\ref{tab:lace-hparams} lists the recovery settings for AgentBoard.
For each layer, \(\mathcal{L}_{\mathrm{QK}}\) and \(\mathcal{L}_{\mathrm{path}}\) compute the KL divergence for every attention head and query position over the context positions that the query position can attend to. Each loss is averaged over attention heads, query positions, and sequences in the batch.

\begin{table}[!ht]
\caption{Recovery settings for AgentBoard (Qwen3-8B and Llama-3-8B-Instruct).}
\label{tab:lace-hparams}
\centering
\small
\resizebox{0.80\columnwidth}{!}{%
\begin{tabular}{@{}ll@{}}
\toprule
\textbf{Setting} & \textbf{Value} \\
\midrule
Training data & AgentGym AgentTraj-L, \(8{,}952\) trajectories \\
Max sequence length & \(4{,}096\) tokens \\
Optimizer & AdamW \\
Schedule & cosine, 3\% warmup, no weight decay \\
\midrule
Recovery epochs & 3 \\
Longer recovery epochs & 4 \\
Recovery learning rate & \(5\times10^{-6}\) \\
Recovery batch size & 64 \\
Precision & bfloat16 \\
\midrule
\(\lambda_{\mathrm{path}}\), \(\lambda_{\mathrm{QK}}\) (AttnAlign) & \(0.1\), \(1.0\) \\
\(\mathcal{L}_{\mathrm{path}}\) only & \(\lambda_{\mathrm{path}}=0.1\), \(\lambda_{\mathrm{QK}}=0\) \\
\(\mathcal{L}_{\mathrm{QK}}\) only & \(\lambda_{\mathrm{path}}=0\), \(\lambda_{\mathrm{QK}}=1.0\) \\
\midrule
Logit distillation & \(\lambda_{\mathrm{KD}}=0.1\), \(T=1\), best of \(\lambda_{\mathrm{KD}} \in \{0.1, 0.5, 1.0\}\), \(T \in \{1, 2, 4\}\)\\
\midrule
Hardware & \(2\times\) NVIDIA H200 \\
\bottomrule
\end{tabular}
}
\end{table}

\subsection{Benchmarks and Evaluation Settings}
\label{app:evaluation-settings}

All models, uncompressed and compressed, are evaluated under identical conditions: the same prompts, generation settings, interaction limits, and judges, using each benchmark's released evaluation code. Unless stated otherwise, decoding is greedy (temperature 0).  Evaluation runs on a single NVIDIA A100 (80\,GB).

\emph{WorfBench} uses its two-shot prompt and default sampling (temperature 0.5, top-$p$ 1, up to 1{,}024 tokens), and sub-tasks are matched with \texttt{all-mpnet-base-v2}.

\emph{StableToolBench} runs a single ReAct-style reasoning chain per query. Each step generates at most 1{,}024 tokens, tool observations are truncated to 1{,}024 tokens, and API calls are served by the cached MirrorAPI virtual server. The solve rate is judged by \texttt{gpt-4o} three times per query, and the three judgments are averaged.

\emph{RECAST} generates up to 2{,}048 tokens per response, and LLM-judged constraints are scored by \texttt{gpt-5-mini}.

\emph{LongBench} follows the official prompts and per-task output budgets. 

\emph{AgentBoard} uses its standard single-agent prompt with one in-context example per task. Each step generates at most 100 tokens, and each trajectory is capped at 30 interaction steps.
We evaluate the full test sets of AlfWorld (134), Jericho (20), PDDL (60), WebShop (251), Tool-Query (60), Tool-Operation (20) and ScienceWorld (90). 

\subsection{Confidence Intervals}
\label{app:confidence-intervals}

Tables~\ref{tab:lace-final-ci}, \ref{tab:lace-final-ci-llama}, \ref{tab:lace-ablation-ci}
and~\ref{tab:lace-ablation-ci-llama} report differences between a model $M$ and a reference model
$R$. In these comparisons, $M$ is one of the recovery strategies (an AttnAlign variant, the longer
recovery strategy, or the logit distillation strategy), and $R$ is the task-loss baseline. $M$ and $R$ are evaluated on the same AgentBoard test
sets.

Let $s_M(e,i)$ be the score (progress rate or success rate) of model $M$ on the $i$-th test instance
of task $e$, where $i = 1,\dots,n_e$ and $n_e$ is the number of test instances in task $e$ (e.g.,
$n_e = 134$ for AlfWorld). As in all reported results, the overall score of $M$ averages first over
the test instances of each task and then uniformly over the seven tasks,
\[
\overline{S}_M = \frac{1}{7}\sum_{e}\frac{1}{n_e}\sum_{i=1}^{n_e} s_M(e,i),
\]
and the reported difference is $\Delta = \overline{S}_M - \overline{S}_R$.

The 95\% confidence interval of $\Delta$ comes from a paired bootstrap over test instances. In each
replicate $b = 1,\dots,B$, with $B = 10{,}000$, we draw for every task $e$ a set of $n_e$ instance
indices $i^{(b)}_{e,1},\dots,i^{(b)}_{e,n_e}$ uniformly at random with replacement from
$\{1,\dots,n_e\}$. We use the same drawn instances for $M$ and $R$, so in every replicate both models are compared on
identical test instances. The replicate difference is
\[
\Delta^{(b)} = \frac{1}{7}\sum_{e}\frac{1}{n_e}\sum_{j=1}^{n_e}
\Big( s_M\big(e, i^{(b)}_{e,j}\big) - s_R\big(e, i^{(b)}_{e,j}\big) \Big).
\]
The interval is given by the 2.5th and 97.5th percentiles of $\Delta^{(1)},\dots,\Delta^{(B)}$, and
a difference is marked as significant ($^{*}$) when its interval excludes zero. Progress rate and
success rate are bootstrapped separately.

\section{Additional Related Work}
\label{app:additional-related-work}

Compressed LLMs are usually evaluated by perplexity and by accuracy on static downstream tasks. A growing line of work shows that these evaluations do not capture how compression changes model behavior in other aspects, such as trustworthiness and agentic capabilities. DecodingTrust~\citep{wang2023decodingtrust} evaluates the trustworthiness of LLMs from eight perspectives, including toxicity, privacy, fairness, adversarial robustness, and machine ethics. Decoding Compressed Trust~\citep{hong2024decoding} applies this evaluation to quantized and pruned LLMs and shows that the effect of compression on trustworthiness differs from its effect on accuracy and depends on the compression method and level. Decomposed Trust~\citep{asante2026decomposed} extends this evaluation to low-rank factorization methods and finds that low-rank factorization improves adversarial robustness and preserves the privacy of training data, but weakens the protection of personal information in conversations, degrades ethical reasoning under zero-shot prompting, and lowers fairness. These studies show that compressed models must be evaluated on the properties and capabilities that matter in their deployment, and not only on accuracy.

ACBench~\citep{dong2025compressed} evaluates how quantization and pruning affect four agentic capabilities, namely action execution, workflow generation, long-context understanding, and real-world application. Our work differs from ACBench in several ways. First, we investigate the effects of low-rank factorization on a broader set of agentic capabilities. 
Second, we examine how performance degradation manifests in the behavior of compressed agents during task execution. We identify failure behaviors, such as repeating an unsuccessful action despite explicit error feedback, and investigate how low-rank factorization alters the distribution of attention over the agent's interaction history. We then use attention replacement experiments to test whether these failures occur less frequently when we move the compressed model's attention weights toward those of the uncompressed model. Third, motivated by the attention distortions identified in our analysis, we investigate whether aligning the attention-weight distributions of the compressed and uncompressed models during recovery training improves agent performance. We compare this approach, AttnAlign, with longer recovery and logit distillation.

Among the recovery strategies that we compare, AttnAlign, which we design to reduce the attention distortions observed in our analysis, generally gives the largest improvement. AttnAlign is related to attention distillation in previous work, such as MiniLM~\citep{wang2020minilm,wang2021minilmv2} and TinyBERT~\citep{jiao2020tinybert}, which train a smaller student model to match the attention-weight distributions of a larger teacher model. AttnAlign instead aligns the attention-weight distributions of a low-rank compressed model with those of the uncompressed model during recovery. The alignment objectives of AttnAlign follow from the two sources of attention mismatch that we identify in low-rank compressed models. \(\mathcal{L}_{\mathrm{QK}}\) targets the error of the low-rank Q/K projections, and \(\mathcal{L}_{\mathrm{path}}\) targets the mismatch that accumulates along the forward path of the compressed model.

\end{document}